# Machine Learning-Based Damage Probability Assessment of Structures in Wildland-Urban Interface Fires

Chenzhi Ma[1,2]; Majid Bavandpour[2]; Negar Elhami-Khorasani[3]; Hamed Ebrahimian[*2]

[1] Department of Civil and Environmental Engineering, University of Nebraska - Lincoln, Omaha, NE, USA

[2] Department of Civil and Environmental Engineering, University of Nevada, Reno, NV, USA

[3] Department of Civil, Structural, and Environmental Engineering, University at Buffalo, Buffalo, NY, USA

*Corresponding author. Email: hebrahimian@unr.edu

## Abstract

Wildland-urban interface (WUI) fires pose growing threats to communities, highlighting the need for reliable estimates of structure-level damage probability to support pre-fire risk assessment and mitigation planning. Despite recent advances in data-driven structure damage prediction, few published studies report both discrimination and probability calibration for risk assessment applications. Key challenges include limited representation of physical fire exposure pathways, insufficient evaluation of generalizability across independent wildfire incidents, and inadequate attention to probability calibration. This study develops an interpretable, physics-guided machine learning-based damage probability assessment of structures in WUI fires. The framework is developed using CAL FIRE Damage Inspection (DINS) records, which encompass structures located inside or within 300 ft of a wildfire perimeter, and integrates building attributes, weather conditions, and geospatial characteristics derived from multiple data sources. A central contribution is the development of physics-informed features that characterize potential flame contact, radiative heating, and ember exposure associated with vegetation and other structures. Probability calibration using leave-one-incident-out predictions improves pooled probability estimates across the held-out incidents, although its effectiveness varies among individual fires. Model performance and generalizability are evaluated using within-incident testing, three independently held-out California wildfire incidents, and an additional assessment involving damaged structures from the 2021 Marshall Fire in Colorado. The proposed framework demonstrates promising predictive performance across independent incidents. The model achieves ROC-AUC values of 0.883 on within-fire testing subset and 0.784 across three independently held-out wildfire incidents. After probabilistic calibration, the pooled held-out Brier score and expected calibration error are 0.193 and 0.074, respectively. Model interpretation using SHapley Additive exPlanations (SHAP) identifies wind gust, vent screening, fuel moisture, and terrain slope among the most influential predictors, while radiative exposure from neighboring buildings and vegetation and ember proxies showing notable contributions to the model predictions. The resulting probabilistic damage model provides a basis for incorporating structure-level damage probabilities into probabilistic wildfire risk and loss assessment frameworks.

**Keywords**: Wildland-urban interface (WUI), fire, damage assessment, machine learning, probabilistic wildfire risk assessment

# 1. Introduction

The expansion of the wildland-urban interface (WUI) places increasing numbers of people and structures in landscapes susceptible to wildfire hazard. Globally, the WUI occupies approximately 4.7% of the land area but contains about 3.5 billion people, nearly half of the world’s population [1]. In the United States, the number of houses in the WUI increased by 41% between 1990 and 2010, while WUI land area increased by 33% [2]. Alongside this expansion, the consequences of wildfires for communities have intensified. Higuera et al. [3] reported a 246% increase in structure loss from wildfires in western United States between the periods of 1999–2009 and 2010–2020. In California alone, wildfires from 2013 to 2018 damaged or destroyed approximately 47,000 structures and caused 189 fatalities [4]. More recently, the Eaton and Palisades fires of January 2025 destroyed more than 16,000 structures in Los Angeles County [5]. These growing consequences underscore the need for quantitative pre-fire risk assessment to inform community planning and mitigation design.

Probabilistic wildfire risk assessment aims to characterize the likelihood and magnitude of potential wildfire-induced losses by integrating ignition, hazard, damage, and loss analyses [6–9]. Considerable research has been devoted to wildfire hazard characterization, using models ranging from empirical and semi-empirical formulations to physics-based simulations to estimate the likelihood of fire spread and characterize fire intensity and potential exposure [10–16]. Efforts have also been made to connect wildfire simulations and burn probabilities to structure loss estimates, as exemplified by tools such as FireLossRate [17]. However, translating wildfire hazard into structure-level damage probabilities remains a significant challenge. Even within the same wildfire perimeter, structures may experience substantially different levels of local fire exposure. Structures exposed to similar conditions may also differ considerably in their susceptibility to ignition and damage. Consequently, wildfire hazard characterization alone may be insufficient to reliably estimate structure-level damage probabilities. To address this challenge, this study develops a machine learning-based framework to estimate damage probability of structures in WUI fires. The proposed framework combines local exposure indicators and building characteristics to estimate the probability of damage to an individual structure given a nearby wildfire.

Developing a framework for estimating structure damage probabilities requires an understanding of the physical mechanisms governing structure ignition and damage in WUI fires. Structures are exposed to fire primarily through three pathways: direct flame contact, radiative heating, and embers. The likelihood of ignition and subsequent damage depends on both the severity of these exposure mechanisms and the susceptibility of the structure to them [18,19]. Local exposure is influenced by wildfire behavior, meteorological conditions, and the spatial configuration and characteristics of surrounding vegetation and structures, while structural vulnerability is influenced by construction materials, building-envelope characteristics, and other design and construction attributes. Consistent with this physical understanding, post-fire empirical and machine-learning studies have identified associations between structure damage and factors such as building spacing, defensible space, surrounding vegetation, neighborhood configuration, and building-envelope characteristics [20–22]. These studies have substantially advanced the understanding of factors associated with structure damage and provide an important foundation for developing data-driven damage probability models.

Despite these advances, several challenges remain in developing a damage probability model suitable for probabilistic wildfire risk assessment. First, existing data-driven approaches often rely on general descriptors of vegetation and building configurations that, while capturing statistical associations with damage, do not explicitly distinguish among the physical pathways of fire exposure. Second, the generalizability of existing models across independent wildfire incidents remains insufficiently evaluated. Predictive performance on structures from incidents represented in model development and training does not necessarily establish model reliability for future wildfires, where hazard conditions, building inventories, and exposure characteristics may differ. Third, considerable emphasis has been placed on binary damage classification, with comparatively little attention to whether predicted probabilities agree with observed damage frequencies. Strong classification performance does not necessarily imply that predicted probabilities are consistent with observed damage frequencies. This distinction is particularly important for probabilistic wildfire risk assessment, where estimated damage probabilities directly influence subsequent loss calculations.

To address these challenges, this study develops a multivariate machine learning model for estimating structure-level damage probabilities in WUI fires. The objective is to estimate the conditional probability of damage, $P(D_i = 1|B_i = 1, \mathbf{x}_i)$, where $D_i = 1$ denotes structure damage, $B_i = 1$ indicates that the structure lies inside or within 300 ft of the mapped wildfire perimeter, and $\mathbf{x}_i$ contains building and environmental parameters. The conditioning event is consistent with the geographic scope of the CAL FIRE Damage Inspection (DINS) database [5] and provides an operational definition of wildfire proximity without implying direct flame contact or uniform exposure across structures. A central methodological contribution is the development of physically informed exposure indicators that characterize potential flame contact, radiative heating, and ember exposure from surrounding vegetation and structures. These indicators are integrated with building attributes, weather conditions and site characteristics to assess the building damage probability. We calibrate the model using leave-one-incident-out predictions and evaluate discrimination and probability accuracy on three independently held-out fires. Furthermore, SHapley Additive exPlanations (SHAP) [23] are employed to examine the contributions of individual predictors and assess the consistency of learned relationships with physical understanding. The resulting damage probability model bridges wildfire hazard characterization and structure-level loss estimation, providing a basis for integration into probabilistic wildfire risk assessment frameworks.

The remainder of this paper is organized as follows. Section 2 presents the damage probability formulation and the physical rationale for feature selection. Section 3 describes the data sources, preprocessing, and feature construction procedures. Section 4 presents the machine-learning methods, probability calibration, and model evaluation metrics. Section 5 reports the results including model performance, generalizability, feature importance, and model interpretation.

Finally, section 5.4 presents the Marshall Fire case study and section 6 discusses assumptions, uncertainties, and limitations.

## 2. Modeling Objective and Physical Rationale

Structure-level damage in WUI fires results from the interaction between fire exposure and structural vulnerability. Understanding the physical mechanisms governing this interaction provides the foundation for formulating the conditional damage probability model and selecting relevant predictors. Structures are exposed to fire primarily through three pathways: direct flame contact, thermal radiation, and firebrands (embers), each involving distinct physical processes and operating over different spatial scales [18,19,24]. Direct flame contact is primarily associated with nearby burning vegetation and structures and depends on fuel characteristics, flame dimensions and orientation, and source-to-structure separation. Radiative heating depends on the thermal characteristics, geometry, orientation, and proximity of burning sources, whereas ember exposure can occur over considerably greater distances and is governed by firebrand generation, atmospheric transport, and deposition. Environmental conditions, including wind speed and direction, fuel moisture, and terrain, influence fire behavior and consequently the severity and spatial distribution of these exposures. Structural vulnerability, in turn, depends on construction materials, building-envelope characteristics, and other building components that influence susceptibility to ignition and subsequent damage. The importance of these characteristics, together with the spatial configuration of surrounding vegetation and structures, is supported by empirical investigations of structure damage in past WUI fires [20–22].

Ideally, a physical-based analysis of building damage in WUI fires would incorporate quantitative measures of fire exposure, such as incident heat flux, flame length, exposure duration, and firebrand deposition. However, such quantities are rarely available at individual structures in historical wildfire records and are challenging to predict reliably for prospective wildfire scenarios. Post-fire damage inspection records primarily document damage outcomes and building characteristics without resolving the local fire dynamics and exposure histories. To address these limitations, the proposed framework introduces physically informed exposure proxies derived from the geometric characteristics and spatial configuration of potential fire sources. These proxies are integrated with building characteristics to represent the interaction between potential fire exposure and structural vulnerability within a computationally tractable damage probability model. It is emphasized that these proxies do not characterize realized fire exposure; they neither explicitly simulate the underlying physical processes nor establish whether, when, or to what extent individual sources contribute to the ignition or damage of the target structure.

### 2.1 Damage Probability Formulation

For structure $i$, the objective is to estimate the probability of damage given that a wildfire reaches its vicinity, accounting for the characteristics of the structure, its potential fire exposure, and the surrounding environmental conditions. The conditional damage probability is expressed as

$$p_i(\mathbf{x}_i) = P(D_i = 1 \,|\, B_i = 1, \mathbf{x}_i) \tag{1}$$

where $D_i$ is a Bernoulli random variable representing the damage state of structure $i$, with $D_i = 1$ and $D_i = 0$ denoting the damaged and undamaged states, respectively. $B_i$ is a binary random variable representing the wildfire proximity or burn event, with $B_i = 1$ indicating that the structure is located inside or within 300 ft of the wildfire perimeter, and $\mathbf{x}_i$ is its parameter (or predictor) vector. The definition of $B_i$ follows the geographic scope of the CAL FIRE Damage Inspection (DINS) database [5] and provides an operational criterion for conditioning the damage probability on wildfire proximity.

The proposed model estimates the probability of structure-level damage. Within a probabilistic wildfire risk assessment framework, these conditional probabilities can be combined with estimates of the likelihood of wildfire reaching individual structures, provided that the hazard assessment adopts a definition of wildfire proximity consistent with $B_i$.

The parameter vector $\mathbf{x}_i$ contains 18 variables in five groups comprising seven building characteristics, six exposure proxies, two weather variables, two surface-fuel variables, and one terrain variable. Collectively, these predictors are intended to characterize the potential exposure of the target structure to surrounding fire sources, its susceptibility, and the environmental conditions influencing fire behavior and exposure.

The damage probability model is developed using historical wildfire observations that link the predictor variables to structure-level damage outcomes documented in the DINS database. For prospective applications, the predictors can be derived from pre-fire building inventories, geospatial datasets, and meteorological conditions associated with the wildfire scenario under consideration. Once trained, the model can therefore estimate damage probabilities for previously unobserved structures and hypothetical wildfire scenarios without requiring post-fire damage information. The reliability of these estimates depends on the quality and completeness of the available input data and the extent to which the building characteristics, environmental conditions, and exposure configurations encountered in prospective applications are represented in the model development dataset.

## 2.2 Physical Rationale for Predictor Selection

The selection of predictors is guided by the physical mechanisms governing structure ignition and damage in WUI fires. The probability of a structure sustaining damage depends on its susceptibility to ignition, the potential exposure to surrounding fire sources, and the environmental conditions influencing fire behavior and exposure. To represent these factors, the parameter vector $\mathbf{x}_i$ introduced in Eq. (1) is partitioned into five subvectors as follows.

$$\mathbf{x}_i = \left[ {\mathbf{x}_{i,b}}^T \;\; {\mathbf{x}_{i,f}}^T \;\; {\mathbf{x}_{i,s}}^T \;\; {\mathbf{x}_{i,t}}^T \;\; {\mathbf{x}_{i,w}}^T \right]^T \tag{2}$$

where $\mathbf{x}_{i,b}$, $\mathbf{x}_{i,f}$, $\mathbf{x}_{i,s}$, $\mathbf{x}_{i,t}$, and $\mathbf{x}_{i,w}$ represent building characteristics, potential fire exposure, surface fuels, terrain and weather, respectively. Together, these five subvectors comprise 18 predictors. Table 1 summarizes the selected predictors, their units, and their primary data sources.

Table 1: Model predictors, data types, physical units, and primary data sources.

| | Predictor | Type | Unit | Primary Source |
|---|---|---|---|---|
| $\mathbf{x}_{i,b}$ | Structure category | Categorical | — | CAL FIRE DINS |
| | Roof construction | Categorical | — | CAL FIRE DINS |
| | Construction year | Numeric | Year | DINS and NSI |
| | Eaves | Categorical | — | CAL FIRE DINS |
| | Vent screening | Categorical | — | CAL FIRE DINS |
| | Patio or carport | Categorical | — | CAL FIRE DINS |
| | Window pane type | Categorical | — | CAL FIRE DINS |
| $\mathbf{x}_{i,f}$ | Building flame | Numeric | $m^2$ | Microsoft building footprints |
| | Tree flame | Numeric | $m^3$ | Canopy-height patches |
| | Building radiation | Numeric | 1 | Microsoft building footprints |
| | Tree radiation | Numeric | m | Canopy-height patches |
| | Tree ember | Numeric | m | Canopy-height patches |
| | Building ember | Numeric | 1 | Microsoft building footprints |
| $\mathbf{x}_{i,s}$ | Fuel type group | Categorical | — | LANDFIRE FBFM40 |
| | Fine fuel load | Numeric | $kg/m^2$ | LANDFIRE FBFM40 |
| $\mathbf{x}_{i,w}$ | Fuel moisture | Numeric | % | ERA5-Land derived |
| | Wind gust | Numeric | m/s | Matched station observations |
| $\mathbf{x}_{i,t}$ | Slope | Numeric | ° | USGS 3DEP |

**Building susceptibility**. The subvector $\mathbf{x}_{i,b}$ is a $7 \times 1$ vector comprising structure category, roof construction, construction year, eaves, vent screening, window pane type, and patio or carport configuration. These seven building characteristics are selected to represent the susceptibility of individual structures to ignition and subsequent damage. Roof construction influences susceptibility to ignition from deposited embers and thermal exposure, while vents and eaves may provide pathways for ember intrusion and subsequent ignition of combustible materials. Window characteristics influence the resistance of the building envelope to flame exposure and the potential for fire penetration. Attached elements, such as patios and carports, may facilitate fire propagation to the main structure by providing additional combustible surfaces for ember accumulation. Construction year and structure category serve as broader indicators of construction materials, practices, and building codes, although neither explicitly characterizes fire resistance, maintenance conditions, or retrofit history. The selection of these characteristics is supported by physical understanding of structure ignition mechanisms and empirical evidence of their associations with structure damage [4,20,22].

**Potential exposure from surrounding structures and canopy vegetation**. The subvector $\mathbf{x}_{i,f}$ is a $6 \times 1$ vector comprising physically informed proxies for potential fire exposure from neighboring structures and surrounding canopy vegetation. Both source types can expose the target structure to direct flame contact, thermal radiation, and embers. However, they differ substantially in fuel composition, combustion behavior, heat release rate, burning duration, and firebrand generation potential. To account for these differences, separate exposure proxies are constructed for each source type and each of the three exposure pathways, yielding six distinct predictors. This representation allows the model to capture differences in the relationships between potential fire exposure and structure damage across source types and exposure mechanisms without prescribing their relative contributions in advance.

The construction of these proxies is guided by the physical characteristics and spatial scales of the respective exposure mechanisms. For direct flame contact, the proximity and geometric extent of potential fire sources are particularly relevant, as flame impingement is influenced by source-to-structure separation, flame dimensions, and flame orientation. For radiative heating, both source size and separation are important, as the incident radiative heat flux depends, among other factors, on the geometry and thermal characteristics of the emitting source and its spatial relationship with the target structure. Accordingly, greater contributions are assigned to larger and closer potential sources. Ember exposure involves atmospheric transport over considerably greater distances and is strongly influenced by wind conditions. Its representation therefore considers potential sources over an extended upwind neighborhood oriented according to the prevailing wind direction. The mathematical formulations, spatial thresholds, directional criteria, and weighting functions adopted for these proxies are presented in Section 3.

Building footprint area and canopy patch area multiplied by mean canopy height are adopted as geometric surrogates for the size of potential structural and vegetative fire sources, respectively. Although these quantities provide spatially resolved information about the geometric extent of potential sources, they do not directly quantify combustible mass, heat release rate, or firebrand generation potential. Structures of comparable footprint area may differ substantially in height, construction materials, and combustible contents, while canopy patches of comparable geometric extent may differ in species, biomass density, and burning characteristics. Consequently, the six exposure proxies are intended to characterize the relative potential for fire exposure based on the geometric characteristics and spatial configuration of surrounding sources under simplified physical assumptions, rather than to quantify the actual magnitude of fire exposure experienced by the target structure.

**Surface fuel**. The subvector $\mathbf{x}_{i,s}$ is a $2 \times 1$ vector comprising the primary fuel group and an aggregated fine-fuel load. Surface fuels constitute an important component of the combustible environment surrounding a structure that is not adequately represented by canopy geometry. The characteristics and spatial distribution of grasses, litter, shrubs, and other surface fuels influence surface-fire spread, fireline intensity, flame characteristics, and the potential for fire to propagate toward structures or ignite surrounding vegetation [11,25,26]. These two predictors complement the canopy-based exposure proxies by representing the surface fuel layer. They are included directly as model predictors; their data sources, aggregation radius, and calculation procedures are described in Section 3.

**Weather and terrain**. The subvector $\mathbf{x}_{i,w}$ is a $2 \times 1$ vector comprising the wind gust and 10-hour fuel moisture. The subvector $\mathbf{x}_{i,t}$ is a $1 \times 1$ vector comprising the terrain slope. Meteorological conditions $\mathbf{x}_{i,w}$ and terrain characteristics $\mathbf{x}_{i,t}$ influence wildfire behavior, the severity and spatial distribution of fire exposure, and the potential for ignition of vegetation and structures. Wind speed affects fire spread, flame orientation, convective heat transfer, and firebrand generation, transport, and deposition. Fuel moisture influences the susceptibility of combustible vegetation to ignition and its subsequent combustion behavior, thereby affecting fire spread and intensity. Terrain slope influences fire propagation through its effects on flame orientation, preheating of unburned fuels, and heat transfer between burning and unburned areas [11]. The influence of wind direction is incorporated indirectly through the construction of $\mathbf{x}_{i,f}$, which characterizes the spatial distribution of potential fire sources relative to the wind direction.

## 3. Data Sources and Feature Construction

This section describes the data sources and processing procedures used to construct the response variable and predictors introduced in Section 2. The DINS database provides historical structure-level damage classifications and building characteristics [5], while the National Structure Inventory (NSI) supplements missing construction year information [27]. Building footprints [28] and canopy-height datasets [29] provide the geometric information required to construct the physically informed exposure proxies [28,29]. Additional geospatial and meteorological datasets, including terrain elevation [30], surface-fuel maps [25,26], atmospheric reanalysis data [31], and weather station observations [32], are used to characterize the environmental conditions associated with individual structures and wildfire incidents. The following subsections describe these datasets, the procedures adopted for data screening, missing data treatment, and spatial and temporal integration, and the quantitative formulation of the exposure proxies and other predictors. Table 2 summarizes how the datasets are used.

Table 2: Data sources and the information used in the model

| Source | Information supplied | Use |
| --- | --- | --- |
| CAL FIRE DINS [5] | Damage state, building attributes, location, and incident date | Response and target-building information |
| NSI 2022 [27] | Construction year and point location | Supplement missing or zero construction years |
| Microsoft Building Footprints [28] | Target and neighboring building outlines | Source area, spacing, and direction |
| Meta canopy-height product [29] | Elevated vegetation height and extent | Canopy patch area and mean height |
| USGS 3DEP [30] | Elevation at approximately 10 m resolution | Local slope |
| LANDFIRE [25,26] | 30 m mapped fuel classes and representative fuel loads | Primary fuel group and fine-fuel load |
| ERA5-Land hourly data [31] | Air temperature, dew point, and wind direction | Fuel moisture and daily wind direction |
| NOAA Global Hourly ISD [32] | Peak gust and sustained wind speeds | Station screening and wind gust speed |

## 3.1 Damage Observations and Building Characteristics

### *3.1.1 Incident Selection*

The CAL FIRE DINS database provides historical records of structure-level damage sustained during wildfires, together with identifiable building and construction characteristics [5]. The attributes reported and the categories used to describe them changed over time. Table 3 summarizes these changes. To improve consistency in the representation of building characteristics and reduce the effects of the limited documentation of undamaged structures in earlier records, the present study considers only wildfire incidents from 2018 onward.

Despite improvements in DINS reporting practices since 2018, the completeness of recorded building characteristics varies considerably across wildfire incidents and damage states. Figure 1 shows the annual proportions of missing entries for selected building characteristics among damaged and undamaged structures in the original DINS dataset from 2018 to 2025, prior to incident screening and data imputation. For each building characteristic, the proportion of missing entries is calculated separately for each year and damage class by dividing the number of structures with missing information for that characteristic by the total number of structures in the corresponding year and damage class. A pronounced improvement in data completeness is observed after 2020, particularly among undamaged structures. For the characteristics presented in Figure 1, the annual proportions of missing entries among undamaged structures range from 54.1% to 98.2% during 2018–2020 and decrease to between 0% and 1.8% during 2021–2025. Such systematic differences in data availability between damaged and undamaged structures may introduce bias into model development.

Given the substantially higher proportions of missing entries among undamaged structures during 2018–2020, additional incident-level eligibility criteria are applied to wildfire incidents occurring during this period. For each incident, the mean proportion of missing entries across the seven building characteristics introduced in Section 2.2 is calculated using undamaged structure records. An incident is retained if the mean proportion of missing entries does not exceed 20% and at least five undamaged structures are documented. The 20% threshold requires that at least 80% of all entries across these fields must be present among undamaged records for that incident. The minimum requirement of five undamaged structures reduces the likelihood of assessing incident-level data completeness based on only a few observations. All records associated with incidents failing either criterion are excluded. Given the substantial improvement in data completeness observed from 2021 onward, subsequent incidents are exempt from this additional screening procedure but remain subject to the record-level preprocessing and eligibility criteria described below. Although this procedure reduces the influence of incomplete inspection records, potential biases associated with historical inspection practices and differences in survey coverage may still persist.

Table 3: Temporal changes in building characteristics and attribute categories recorded in the DINS database. The table summarizes the introduction of additional building characteristics and changes in the reporting categories of existing characteristics across incident years.

| Characteristic | Year(s) | Added categories or field | Removed categories |
| --- | --- | --- | --- |
| Roof construction | 2018 | Asphalt (2018); Concrete (2018); Metal (2018); Other (2018); Tile (2018); Wood (2018) | Combustible (2018); Fire Resistant (2018) |
| Vent screen | 2017-2018 | Mesh Screen $\leq$ 1/8 in. (2018); Mesh Screen > 1/8 in. (2018); No Vents (2017); Unscreened (2018) | Screened (2018); Unscreened (2017) |
| Exterior siding | 2019-2020 | Metal (2019); Other (2019); Stucco Brick Cement (2020); Vinyl (2019); Wood (2019) | Combustible (2019); Ignition Resistant (2019) |
| Window pane | 2018 | No Windows (2018) | – |
| Deck on grade | 2018 | First recorded in 2018 | – |
| Deck elevated | 2018 | First recorded in 2018 | – |
| Patio or carport | 2018 | First recorded in 2018 | – |
| Fence attached | 2018 | First recorded in 2018 | – |

Note: “Year(s)” indicates the years in which changes in the recorded characteristics or their associated categories were observed. “Added categories or field” and “Removed categories” refer to categories that appeared or ceased to appear in the inspection records relative to the preceding year, respectively. The years in parentheses indicate when each change was observed. “First recorded in 2018” indicates that a building characteristic was first documented in the available dataset in 2018. A dash (–) indicates that no corresponding change was identified. These changes reflect observed reporting patterns in the DINS database and may include changes in classification terminology or data availability.

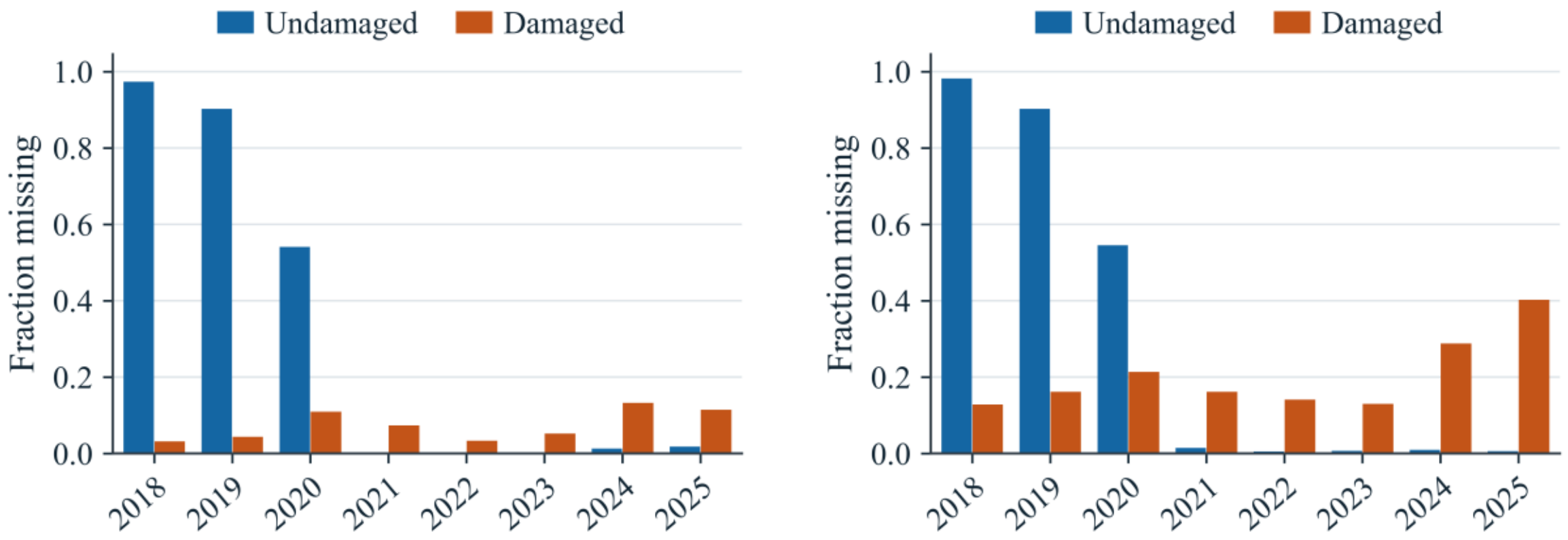

(a) (b)

Figure 1: Proportion of missing entries for selected building characteristics among damaged and undamaged structures in the DINS dataset from 2018 onward: (a) roof construction, and (b) window pane type. The corresponding annual counts are provided in Appendix Figure A2.

### *3.1.2 Damage States*

The DINS database classifies structure damage into five states: No Damage, Affected (1–9%), Minor (10–25%), Major (26–50%), and Destroyed (>50%). As shown in Figure 2, the No Damage and Destroyed categories collectively account for approximately 95% of the records in the dataset, indicating a limited representation of intermediate damage states. The relatively small number of observations in these intermediate categories presents challenges for developing and validating the damage probability model. Accordingly, the present study adopts a binary representation of structure damage, in which the Affected, Minor, Major, and Destroyed states are consolidated into a single Damaged category, while the No Damage category is retained as the alternative outcome. This representation is consistent with the Bernoulli damage variable defined in Section 2.1. The resulting framework estimates the conditional probability of a structure sustaining any recorded damage, irrespective of its severity. Although the framework provides a basis for incorporating structure-level damage probabilities into probabilistic wildfire risk assessment, it does not distinguish among different damage states.

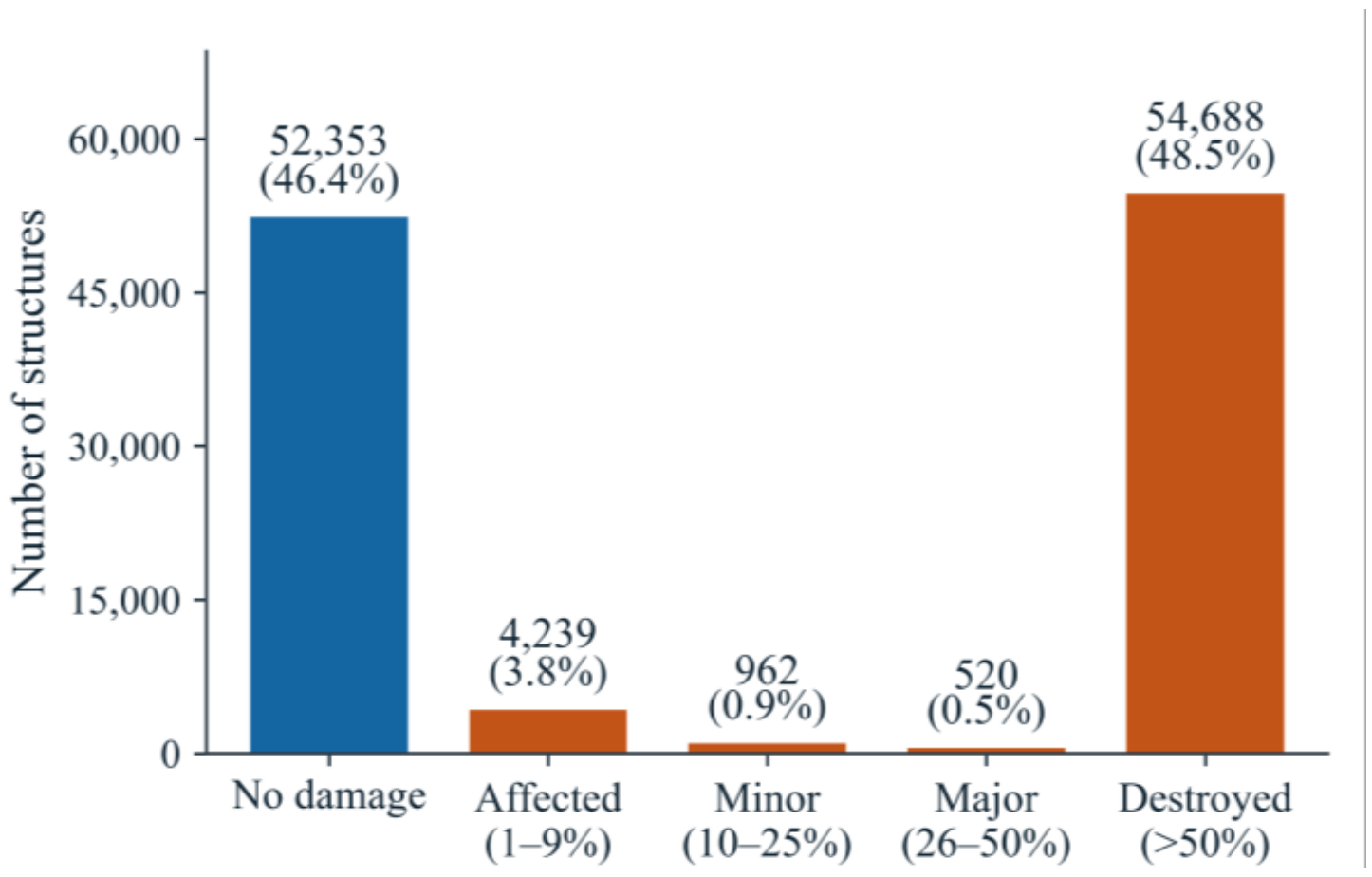

Figure 2: Distribution of recorded structure damage states in the DINS dataset for wildfire incidents between 2018 and 2025 before incident selection.

### *3.1.3 Building Characteristics*

Following the physical rationale presented in Section 2.2, seven building characteristics are retained from the DINS database. Missing values in the building characteristics are addressed through a two-stage procedure that combines information from an independent building inventory with information available from other structures associated with the same wildfire incident. In the first stage, missing or zero construction years are supplemented using the National Structure Inventory (NSI) [27], a nationwide building inventory containing information on structure locations and characteristics, including construction year. Each DINS record with a missing construction year is spatially matched to the nearest NSI record within a maximum search distance of 100 m. When a corresponding NSI record is identified, the year from the nearest eligible NSI record is assigned as an estimate. This procedure assumes that spatial proximity between records in the two inventories provides a reasonable basis for identifying corresponding structures. However, uncertainties in recorded geographic coordinates, the presence of multiple structures within individual parcels, and closely spaced buildings may result in incorrect associations. Furthermore, construction year does not necessarily reflect subsequent modifications or retrofits that may influence a structure's fire resistance. Records for which a usable construction year cannot be obtained are excluded before proceeding to the second stage. Figure A1 summarizes the number of records retained at each stage.

In the second stage, missing values in the remaining building characteristics are imputed using information from structures associated with the same wildfire incident and having similar construction years. For each missing attribute, up to five structures with available values for that attribute and construction years closest to that of the target structure are identified as donor records. Missing categorical attributes are assigned the most frequently occurring category among the selected donor records. This procedure is based on the assumption that structures within the same wildfire incident and constructed during similar periods are likely to share comparable construction practices, materials, and building characteristics. The validity of this assumption may vary depending on the heterogeneity of the building stock, differences in structure categories, local construction practices, and the extent of subsequent building modifications. In addition, the sequential implementation of the imputation procedure allows previously imputed values to serve as donor information for subsequent imputations, potentially propagating errors and reducing the variability represented in the completed dataset. Consequently, imputed attributes should be regarded as estimates of missing building characteristics rather than observed quantities. The uncertainties introduced through spatial matching and attribute imputation constitute potential sources of uncertainty in the resulting damage probability estimates and are further discussed in Section 6.

## 3.2 Spatial and Environmental Inputs

**Building footprints.** Building footprints are obtained from the Microsoft Building Footprints dataset [28], a nationwide set of building polygons extracted from high-resolution aerial and satellite imagery acquired primarily between 2018 and 2020 using a deep learning-based segmentation model. Unlike the point-based records of DINS, these polygons provide information on the areas, shapes, and edge-to-edge separations of the target and neighboring structures, which are relevant to characterizing the spatial arrangement of potential fire sources [20].

**Canopy patches.** Tree canopy is taken from the Meta global canopy height map [29], which is a 0.6 m resolution raster of canopy height derived from Maxar satellite imagery acquired between 2018 and 2020 using a deep-learning model. The map represents trees and tall shrubs rather than surface fuels, grasses, or ground cover. Canopy pixels exceeding a specified height threshold of 2 m are grouped into contiguous canopy patches, each characterized by its area and mean height. The product of these two quantities, referred to as canopy volume, serves as the fuel-quantity proxy, analogous to the footprint area of a building. This quantity does not represent combustible mass or actual fuel load, as it does not account for crown density, species, canopy gaps, moisture content, or the fraction of vegetation consumed during a fire. Additional uncertainties arise from the segmentation of canopy patches, which may merge neighboring canopies or divide continuous canopies, and discrepancies between imagery acquisition dates and wildfire occurrence dates. The method therefore characterizes the geometry of potential fire sources rather than reconstructing the vegetation consumed during individual wildfire incidents.

**Surface fuel.** Surface-fuel information is obtained from the LANDFIRE Scott and Burgan 40 fire behavior fuel model layer [25,26]. Mapped fuel classes are intersected with a 60 m buffer around each building footprint. The primary fuel group is defined as the group occupying the largest burnable area within the buffer. If no burnable fuel is present, the primary fuel group is designated as non-burnable. The retained groups are grass, grass-shrub, shrub, timber understory, timber litter, and non-burnable.

For each mapped fuel class, the fine-fuel load is calculated as the sum of the 1-hour dead, live herbaceous, and live woody fuel loads specified in the Scott and Burgan fuel model tables [25]. These quantities are converted to $kg/m^2$ and averaged over the entire buffered area using area-based weights, with non-burnable areas assigned zero fuel load. This predictor complements the canopy volume indicator by characterizing surface-fuel conditions. The 60 m buffer is selected as twice the 30 m spatial resolution of the LANDFIRE dataset, providing a consistent spatial scale for aggregating surface-fuel characteristics around each building.

**Terrain.** Terrain slope complements the surface-fuel, building, and canopy descriptors, as local topography influences fire spread and behavior [11,30]. Slope is derived from the USGS 3D Elevation Program digital elevation model at approximately 10 m spatial resolution [30] and averaged around each building. This scalar predictor characterizes local terrain steepness but does not account for slope aspect or the relative orientation of the slope, target structure, wind, and direction of fire spread.

**Weather data.** Two meteorological predictors are assigned to each building: 10-hour fuel moisture content and wind gust speed. Fuel moisture is estimated using ERA5-Land reanalysis data [31], which provide spatially consistent meteorological information across the study area. Wind gust speeds are obtained from ground-based weather stations [32] to capture short-duration wind extremes that may be attenuated by the spatial and temporal averaging inherent in gridded meteorological products.

The 10-hour dead-fuel moisture content ($MC_{10}$) is selected as a representative indicator of the moisture conditions of dead vegetation and its susceptibility to ignition. Fuel moisture influences the energy required to evaporate water from combustible materials before ignition and consequently affects fire spread and intensity. Although different fuel classes respond to atmospheric conditions over different timescales, the present study adopts a simplified equilibrium-based formulation to provide a consistent measure of fuel moisture across wildfire incidents. Under this formulation, the estimated 1-hour and 10-hour dead-fuel moisture contents are proportional to the same equilibrium moisture content ($EMC$). Consequently, including both variables would introduce redundant information into the model.

Hourly air temperature and dew-point temperature at 2 m above ground are extracted from ERA5-Land at the grid cell corresponding to each structure and averaged over the day of incident onset. Relative humidity is subsequently calculated from the daily mean air and dew-point temperatures. Following the equilibrium moisture relationships adopted in the National Fire Danger Rating System (NFDRS) [33], the $EMC$ and $MC_{10}$ are estimated as

$$EMC = \begin{cases} 0.03229 + 0.281073H - 0.000578TH & H < 10 \\ 2.22749 + 0.160107H - 0.014784T & 10 \le H < 50 \\ 21.0606 + 0.005565H^2 - 0.00035HT - 0.483199H & H \ge 50 \end{cases} \tag{3}$$

$$MC_{10} = 1.28\, EMC \tag{4}$$

where $T$ is the air temperature in degrees Fahrenheit and $H$ is the relative humidity expressed as a percentage. Both $EMC$ and $MC_{10}$ are expressed as percentages of dry fuel mass. This simplified formulation provides an indicator of atmospheric drying conditions but does not explicitly account for antecedent precipitation, solar radiation, or the time-dependent moisture response of individual fuel particles.

Wind gust speed is selected to characterize short-duration wind extremes that may substantially influence fire propagation, flame inclination, and firebrand transport. Although sustained wind speed characterizes the prevailing wind conditions, transient increases in wind speed may produce periods of substantially greater fire exposure. Ground-based observations are therefore obtained from the NOAA Global Hourly Integrated Surface Database (ISD) [32] to characterize these wind extremes. For each wildfire incident, wind observations are collected over a 48-hour window extending from 24 hours before to 24 hours after the recorded incident onset. This window accommodates uncertainty in the timing of structure ignition relative to incident onset. For each structure, weather stations within a 40 km radius are initially selected. The search radius is extended to 80 km when fewer than two stations are available. This adaptive search procedure balances the spatial proximity of weather observations against the availability of multiple stations for characterizing regional wind conditions. To reduce the influence of stations reporting substantially lower wind speeds than surrounding stations, an additional screening procedure is applied. For each structure, the relative difference between the highest and lowest station-specific peak sustained wind speeds is calculated as

$$R_i = \frac{U_{i,\max} - U_{i,\min}}{U_{i,\max}} \tag{5}$$

where $U_{i,\max}$ and $U_{i,\min}$ denote the maximum and minimum values, respectively, of the peak sustained wind speeds recorded at the selected stations during the observation window. When $R_i > 0.5$, the station reporting the lowest peak sustained wind speed is excluded. Sustained wind observations are used for this screening because they are reported more consistently than wind gusts, providing a more complete basis for comparing wind conditions across stations. The adopted threshold is an empirical criterion intended to limit the influence of unusually low wind observations.

The wind gust predictor assigned to structure $i$ is subsequently calculated as the arithmetic mean of the available station-specific peak gust speeds:

$$G_i = \frac{1}{N_i} \sum_{j=1}^{N_i} G_{j,\text{peak}} \tag{6}$$

where $N_i$ is the number of retained stations with available gust observations and $G_{j,\text{peak}}$ is the maximum gust speed recorded at station $j$ during the observation window. Averaging station-specific peak gust speeds preserves information on regional wind extremes while reducing sensitivity to isolated observations that may reflect highly localized wind conditions. The resulting predictor characterizes the regional severity of wind gusts during the incident. The daily mean wind direction from ERA5-Land on the incident start date defines the upwind axis used to construct the exposure proxies.

The adopted procedure provides a computationally tractable characterization of meteorological conditions across wildfire incidents. However, local topography, atmospheric turbulence, surrounding buildings and vegetation, and fire-atmosphere interactions can substantially modify the magnitude and direction of near-surface winds. Additional uncertainties arise from the spatial distribution of weather stations, the selected observation window, and the station screening and aggregation procedures. Given the strong influence of wind on wildfire behavior and structure exposure, uncertainties in wind characterization may affect both the relationships learned during model development and the reliability of damage probability predictions across wildfire incidents.

## 3.3 Construction of Flame, Radiation, and Ember Exposure Proxies

As discussed in Section 2.2, the potential fire exposure of a target structure is characterized through three primary mechanisms: direct flame contact, thermal radiation, and ember exposure. For each mechanism, separate exposure proxies are constructed for surrounding buildings and vegetation, resulting in six predictors. These proxies characterize potential exposure based on the geometry and spatial configuration of surrounding combustible sources and their relative orientation with respect to the prevailing wind direction. Figure 3 illustrates the source selection rules. The distances and angular limits are modeling assumptions, rather than validated boundaries of ignition or resolved measures of heat and firebrand transfer.

Let $i$ denote the target structure, $j$ a potential fire source, and $s$ the source type (building or canopy patch). The geometric extent of each source $q_j$ is defined as the full footprint area for a building, or the canopy volume for a canopy patch. The parameter $q_j$ serves as a geometric proxy for the potential magnitude of individual fire sources. This assumption is motivated by the fundamental energy balance of combustion [34]. For a burning source $j$, the total heat released can be expressed as $Q_j = m_j \Delta h_{c,\text{eff}}$, where $m_j$ is the mass of fuel consumed and $\Delta h_{c,\text{eff}}$ is the effective heat of combustion. Accordingly, for sources of the same type with comparable fuel composition and combustion efficiency, the total heat released is approximately proportional to the mass of fuel consumed. Assuming further that the fraction of available fuel consumed and the characteristic burning duration are comparable within each source type, the mean heat release rate can also be approximated as proportional to the available fuel mass. These considerations provide a physical basis for adopting building footprint area and canopy volume as linear surrogates for potential fire source strength, under the assumption of comparable fuel mass per unit footprint area and canopy volume, respectively. Variations in fuel loading, material composition, ventilation, and burning duration introduce uncertainties into this approximation.

The spatial relationship between the target structure and each source is characterized by the minimum edge-to-edge separation distance, $d_{ij}$, and the relative orientation of their centroids with respect to the wind direction. The angular deviation from the upwind direction is denoted by $\theta_{ij}$. Additionally, $a_{ij}$ and $c_{ij}$ denote the along-wind and crosswind components of the centroid separation, respectively, with positive $a_{ij}$ indicating an upwind source. All distances are measured in meters and angles in degrees.

For each source type $s$, the sets of potential sources contributing to flame contact, radiation, and ember exposure are denoted by $\mathcal{F}_{i,s}$, $\mathcal{R}_{i,s}$, and $\mathcal{E}_{i,s}$, respectively. The selection criteria and weighting functions adopted for each exposure mechanism are described below.

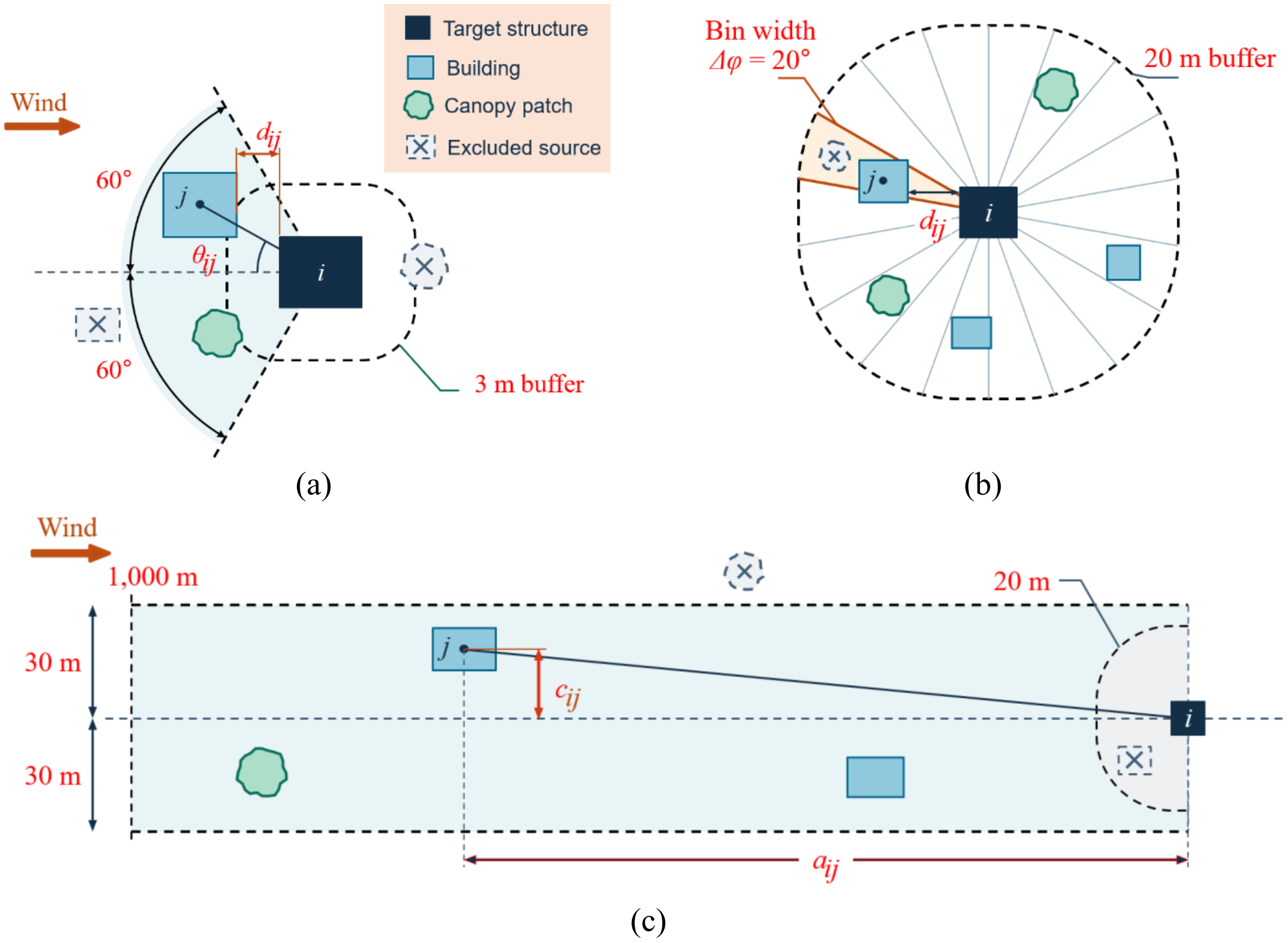

Figure 3: Schematic presentation of source selection process for the six exposure proxies: (a) direct flame contact, (b) thermal radiation, and (c) ember exposure.

**Flame contact proxies**. Direct flame contact occurs when flames from a burning source reach the exposed surface of a target structure, resulting in intense convective heating. The likelihood of flame impingement depends on the separation distance, flame length, and flame inclination, the latter of which is influenced by wind conditions. Once flame impingement occurs, the convective heat flux at the exposed surface can be expressed as $q''_{\text{conv}} = h_c(T_g - T_s)$, where $h_c$ is the convective heat transfer coefficient, $T_g$ is the local gas temperature, and $T_s$ is the surface temperature [35]. Under such conditions, the magnitude of convective heating is primarily governed by the local thermal and flow conditions at the exposed surface. The separation distance influences whether flame contact occurs but does not explicitly enter the convective heat transfer equation. Accordingly, a threshold-based representation is adopted in which separation distance and relative orientation determine the eligibility of potential sources. A uniform distance weighting is assigned to all qualifying sources, while differences in their potential fire source strength are represented through their respective geometric quantities $q_j$. This approximation assumes comparable conditions of flame impingement within the selected neighborhood and neglects variations in contact probability, duration, and intensity with separation distance.

To characterize this exposure mechanism, potential sources located within 3 m of the target structure and within the upwind sector are selected. The 3 m limit focuses on adjacent fuels at a distance comparable to the 10 ft spacing examined in outdoor shed fire experiments [36]. The upwind sector extends 60° on either side of the wind axis, for a total angle of 120°, which allows for oblique flame tilt and local departures from the daily mean wind direction. Accordingly, the flame source set is defined as

$$\mathcal{F}_{i,s} = \left\{ j \in s : 0 < d_{ij} \leq 3 \text{ m}, \left| \theta_{ij} \right| \leq 60^{\circ} \right\} \tag{7}$$

The flame contact exposure proxy is calculated as the sum of the geometric quantities of the selected sources:

$$\mathbf{x}_{i,s,flame} = \sum_{j \in \mathcal{F}_{i,s}} q_j \tag{8}$$

This formulation characterizes the extent of potential combustible sources in the immediate upwind surroundings of the target structure, consistent with the importance of nearby fuels in structure ignition [18,24]. Each qualifying source contributes its entire footprint area or canopy volume, irrespective of the fraction located within the specified distance.

**Radiation proxies**. A burning source can irradiate a target in any direction. For an isotropic point source, the incident radiant heat flux on a surface facing the source in a transparent medium is $q_{\text{rad}}'' = \chi_r \dot{Q}/(4\pi r^2)$, where $\chi_r$ is the radiative fraction, $\dot{Q}$ is the heat release rate, and $r$ is the distance to the source. The inverse square arises because the emitted power spreads over an area proportional to $r^2$. To represent the potential contribution of nearby sources, buildings and canopy patches located within 20 m of the target structure are considered as candidate radiative sources. In crown fire experiments, some wood walls ignited at 10 m, while no panels ignited at 20 or 30 m [37]. This provides context for the 20 m search radius. To approximately account for radiation shielding by intervening objects, the surrounding neighborhood is divided into 20° angular bins. Within each bin, only the nearest candidate source is considered, irrespective of its source type. The retained sources are subsequently grouped into buildings and canopy patches to establish the source sets $\mathcal{R}_{i,s}$. The radiative exposure proxy is then calculated as

$$\mathbf{x}_{i,s,radiation} = \sum_{j \in \mathcal{R}_{i,s}} \frac{q_j}{\left[\max(d_{ij}, 0.5)\right]^2} \tag{9}$$

The inverse-square distance weighting assigns greater contributions to larger and closer sources, while the minimum distance of 0.5 m limits excessively large weights at small separations.

It should be noted that this formulation is a geometric approximation of potential radiative exposure and does not explicitly account for source temperature, emissivity, radiative view factors, or exposure duration. The adopted 20 m distance defines the spatial extent of the proxy rather than a physical limit for radiative ignition. A source may contribute to both flame contact and radiative exposure proxies.

**Ember proxies.** Unlike direct flame contact and thermal radiation, firebrands can be transported over considerable distances, potentially exposing structures to burning sources beyond their immediate surroundings [24,38]. To characterize this mechanism, potential sources are selected within an extended upwind neighborhood, defined by an edge-to-edge separation between 20 and 1,000 m and a maximum crosswind centroid offset of 30 m. The lower bound isolates sources beyond the radiation neighborhood. Nearby fires also generate embers, so this choice omits a component of short-range exposure. The 1,000 m range is comparable to the 90th percentile of observed spotting distances [38]. A fixed half-width of 30 m favors sources aligned with the wind and omits lateral plume expansion. The set $\mathcal{E}_{i,s}$ includes sources defined as

$$\begin{aligned} \mathcal{E}_{i,s} = \{ j \in s : 20 \text{ m} < d_{ij} \leq 1000 \text{ m}, \\ a_{ij} > 0, |c_{ij}| \leq 30 \text{ m} \} \end{aligned} \tag{10}$$

The ember exposure proxy is calculated by weighting the geometric quantities of the selected sources according to their along-wind distances as follows.

$$\mathbf{x}_{i,s,ember} = \sum_{j \in \mathcal{E}_{i,s}} \frac{q_j}{(a_{ij} + 0.5)^2} \tag{11}$$

This formulation assigns greater contributions to larger and closer upwind sources, with a 0.5 m offset to limit excessively large weights at small along-wind distances. The directional source selection provides a simplified representation of preferential firebrand transport along the prevailing wind direction.

The adopted spatial boundaries and distance weighting constitute empirical modeling assumptions rather than a physically resolved firebrand transport model. Firebrand generation, lofting, turbulent dispersion, burnout, deposition, and subsequent ignition are not explicitly modeled. Although wind speed is not incorporated directly into the weighting function, wind gust speed is included as a separate predictor in the damage probability model.

## 4. Machine Learning Model Development and Evaluation

This section presents the procedures adopted for training, selecting, calibrating, and evaluating the machine learning model. Three wildfire incidents are reserved for independent evaluation, while the remaining incidents are used for model development. Candidate machine learning algorithms are tuned and compared through cross-validation within the training subset. For the selected algorithm, leave-one-incident-out predictions are used to develop a probability calibration function and establish a classification threshold. The uncalibrated and calibrated predictions are compared on the within-incident test subset and the three held-out incidents to assess predictive discrimination, probability accuracy, and calibration. Model explainability tools are employed to examine the contributions of individual predictors and interpret the learned relationships.

## 4.1 Dataset Partitioning

Following the data screening and preprocessing procedures described in Section 3, the final modeling dataset comprises 46,900 buildings across 44 wildfire incidents, each containing at least 50 inspected buildings. Of these buildings, 48.5% are classified as damaged, resulting in a relatively balanced distribution of the two damage classes.

The dataset is partitioned at two levels to evaluate both within-incident predictive performance and model generalizability across independent wildfire incidents. First, three incidents, North Complex (1,725 buildings, 75% damaged), Borel (322 buildings, 51% damaged), and Mountain (1,422 buildings, 23% damaged), are reserved exclusively for independent evaluation and excluded from model training, hyperparameter selection, and probability calibration. These incidents are selected to represent substantially different observed damage rates and collectively comprise 3,469 buildings (7.4% of the dataset) while reserving sufficient incidents for training.

The remaining 43,431 buildings across 41 wildfire incidents constitute the model development dataset. This dataset is partitioned into training (70%; 30,401 buildings) and testing (30%; 13,030 buildings) subsets using stratified random sampling to preserve the relative proportions of the two damage classes. Appendix Table A1 summarizes the dataset partitions and corresponding damage-class distributions, while Appendix Table A2 provides the individual wildfire incidents, sample sizes, and their respective roles in model development and evaluation.

## 4.2 Candidate Models and Hyperparameter Selection

Five machine learning algorithms are evaluated to capture linear and nonlinear relationships between the input features and structure damage probability: logistic regression (LR) [39], random forest (RF) [40], extra trees (ET) [41], categorical boosting (CatBoost) [42], and extreme gradient boosting (XGBoost) [43]. LR serves as a parametric baseline model that represents the log-odds of damage as a linear combination of the transformed predictors. RF and ET are tree-based ensemble methods that aggregate predictions from multiple randomized decision trees to capture nonlinear relationships and feature interactions while reducing prediction variance. CatBoost and XGBoost are gradient boosting algorithms that sequentially construct decision trees to minimize a specified loss function. CatBoost incorporates specialized strategies for handling categorical features, whereas XGBoost employs a regularized objective function and efficient tree-building procedures to control model complexity and mitigate overfitting. A random-score baseline is evaluated on the same subsets as the five fitted classifiers. Collectively, these algorithms provide a range of modeling capabilities with varying degrees of flexibility, complexity, and interpretability, enabling a comparative evaluation of their suitability for developing the proposed damage assessment framework.

Hyperparameters are optimized separately for each candidate algorithm through randomized search over predefined parameter spaces using five-fold stratified cross-validation on the training subset. Stratification preserves the relative proportions of damaged and undamaged structures across folds. For each algorithm, the hyperparameter configuration yielding the highest mean cross-validation F1-score for the damaged class is retained. To mitigate overfitting, the hyperparameter search incorporates regularization, restrictions on tree complexity, and subsampling, as applicable to each algorithm. For the two gradient boosting algorithms, early stopping is additionally implemented using an internal validation subset within each training fold.

Although damaged and undamaged structures are approximately balanced in the pooled training subset, substantial differences in damage prevalence exist across individual wildfire incidents. Specifically, undamaged structures constitute the majority of observations in 36 of the 41 development incidents in the training subset, with a median incident-level damage rate of 22.2%. The relatively balanced class distribution in the pooled dataset is largely attributable to the Eaton and Palisades fires, which collectively account for 84.5% of all damaged structures in the training subset. Consequently, the aggregate class distribution obscures the predominance of undamaged structures in most wildfire incidents. To investigate whether assigning greater importance to damaged structures during model training improves their detection, two class-weight ratios of 1:1 and 1:2 for undamaged and damaged structures, respectively, are considered as part of the hyperparameter search. The latter assigns twice the weight to each damaged structure in the model fitting criterion.

Monotonic constraints are imposed on two meteorological predictors in all four tree-based ensemble models. Holding all other predictors constant, the predicted damage probability is constrained to be nondecreasing with wind gust speed and nonincreasing with 10-hour dead-fuel moisture content. Stronger wind gusts can accelerate fire spread, increase flame inclination toward downwind structures, and facilitate firebrand transport. Conversely, higher fuel moisture content increases the energy required for moisture evaporation before ignition, thereby reducing fuel receptivity and potentially limiting fire spread [11,19]. These physical mechanisms motivate the assumed directions of response while allowing the magnitude and nonlinear form of the relationships to be learned from the data.

## 4.3 Probability Calibration and Decision Threshold

A classifier trained on pooled data from multiple wildfire incidents may effectively discriminate between damaged and undamaged buildings within those incidents, but the reliability of its predicted probabilities may not transfer to unseen incidents with different fire characteristics and damage rates. Given the intended application of the damage assessment framework in pre-fire risk assessment, probability calibration is performed using predictions for incidents excluded from classifier fitting. The three held-out incidents identified in Section 4.1 remain excluded from the calibration and threshold selection procedures.

Calibration data are generated through a leave-one-incident-out procedure within the model development dataset, as summarized in Table 4. Among the 41 incidents, thirteen incident groups containing at least 300 buildings and representing both damage classes are selected for this procedure. With ten nominal probability bins, 300 structures provide about 30 observations per bin before ties are considered. This cutoff reduces the risk that very small groups dominate the comparison through sampling noise. For each incident group, the classifier is trained using data from all other development incidents, with the previously selected hyperparameters, and subsequently used to predict damage probabilities for the excluded incident. Repeating this procedure across the 13 incident groups yields 38,994 predicted probabilities and their corresponding observed damage outcomes, collectively constituting the calibration dataset.

Two probability calibration methods are evaluated: Platt scaling [44], which establishes a parametric logistic relationship between the logit of the predicted probability and the observed outcome, and isotonic regression [45,46], which establishes a nonparametric, non-decreasing relationship. The relative performance of these methods is evaluated through a second leave-one-incident-out procedure using the previously generated calibration dataset. In each iteration, the calibration function is fitted using prediction-outcome pairs from 12 incident groups and evaluated on the remaining incident group. The calibration method yielding the lowest mean incident-level expected calibration error ($ECE$) is selected. Based on this criterion, isotonic regression is selected and fitted to the complete calibration dataset to establish a common calibration function.

Table 4: Probability calibration and threshold selection process for XGBoost.

1. Select the 13 development incident groups with at least 300 structures and both damage classes.
2. Omit one eligible group and fit XGBoost to the other groups with the selected hyperparameters.

   Predict damage probabilities for the omitted group. Repeat steps 2 and 3 for all 13 groups and pool the 38,994 prediction-outcome pairs.
3. Set aside the pairs from one group. Fit Platt scaling and isotonic regression to the pairs from the other 12 groups.

   Compute $ECE$ for each method on the omitted group using Eq. (15). Repeat steps 4 and 5 for each group, keeping the XGBoost predictions fixed.
4. Select the method with the lowest mean $ECE$ across groups and refit it to all 38,994 pairs.
5. Apply the selected function to the pooled predictions. Maximize Youden’s index in Eq. (12) to select the threshold (0.5051).
6. Apply the fixed function and threshold to the held-out predictions of the model trained on 30,401 structures.

**Decision threshold.** For applications requiring a binary outcome, a structure is classified as damaged if its calibrated probability equals or exceeds a threshold $t$. We choose $t$ by maximizing Youden’s index [47], defined as follows on the pooled calibration records.

$$J(t) = \frac{\text{TP}}{\text{TP} + \text{FN}} + \frac{\text{TN}}{\text{TN} + \text{FP}} - 1 \tag{12}$$

where TP and FN are the numbers of damaged structures correctly identified and missed, respectively. TN and FP are the numbers of undamaged structures correctly classified and incorrectly flagged as damaged. The first fraction is sensitivity, which is the proportion of damaged structures identified. The second is specificity, which is the proportion of undamaged structures correctly classified. An increase of one percentage point in sensitivity offsets a decrease of one percentage point in specificity, regardless of how many structures belong to each class.

The threshold is determined using the calibrated probabilities and observed outcomes of the pooled calibration dataset, yielding a value of 0.5051. Buildings with calibrated damage probabilities equal to or greater than this threshold are classified as damaged. Nevertheless, the continuous damage probability remains the primary output of the model for probabilistic risk assessment.

Finally, the selected calibration function and classification threshold are applied to predictions generated by the classifier trained on the 30,401-building training subset. Uncalibrated and calibrated predictions are evaluated for the three independently held-out incidents, both individually and collectively. Because the calibration dataset includes buildings from the within-incident testing subset, the calibrated performance on this subset serves as a diagnostic assessment rather than an independent evaluation of calibration performance.

## 4.4 Evaluation Metrics

Model performance is evaluated in terms of classification performance, predictive discrimination, and the accuracy and calibration of predicted damage probabilities.

**Classification performance.** Three threshold-dependent metrics are considered: accuracy, precision, and F1-score. Accuracy represents the proportion of correctly classified buildings. Precision and F1 are calculated separately for each class and averaged using the observed class proportions as weights. For the damaged class, precision measures the proportion of predicted damaged buildings that are correctly classified. The F1-score is the harmonic mean of precision and recall. A classification threshold of 0.5 is adopted for the uncalibrated probabilities, while the threshold for calibrated probabilities is determined following the procedure described in Section 4.3.

**Predictive discrimination.** The ability of the model to distinguish between damaged and undamaged buildings independently of a specific classification threshold is evaluated using the area under the receiver operating characteristic curve (ROC-AUC) [48] and the area under the precision-recall curve (PR-AUC)[49]. ROC-AUC measures how well the model ranks damaged buildings above undamaged buildings by predicted damage probability. In this study, PR-AUC is estimated using average precision, which weights precision at each threshold by the corresponding increase in recall. Higher values of both metrics indicate better discrimination.

**Probability accuracy.** Given the intended application of the damage probability in probabilistic wildfire risk assessment, particular emphasis is placed on the reliability and numerical accuracy of the predicted damage probabilities. The Brier score ($BS$) [50] measures the mean squared difference between predicted probabilities and observed binary damage outcomes as follows.

$$BS = \frac{1}{N}\sum_{i=1}^{N}(p_i - y_i)^2 \tag{13}$$

where $N$ is the number of evaluated buildings, $p_i$ is the predicted damage probability for building $i$, and $y_i \in \{0,1\}$ is its observed damage state. Lower values of $BS$ indicate more accurate probability predictions. The Brier score reflects both probability calibration and predictive resolution and, therefore, does not independently quantify calibration error.

To evaluate probability accuracy relative to a reference prediction, the Brier skill score ($BSS$) [51] is calculated as

$$BSS = 1 - \frac{BS}{\overline{y}(1 - \overline{y})} \tag{14}$$

where $\bar{y}$ is the fraction of buildings observed to be damaged, and $\overline{y}(1 - \overline{y})$ is the $BS$ of a reference prediction that assigns every building this same probability $\bar{y}$. For example, if 30 of 100 structures sustain damage, the reference assigns 0.30 to all 100 and has a $BS$ of 0.21. A positive $BSS$ indicates an improvement over this reference, zero indicates equal accuracy, and a negative value indicates poorer accuracy. This comparison is retrospective because $\bar{y}$ is known only after inspection. $BSS$ is undefined when the set contains a single class.

**Probability calibration.** Probability calibration is further assessed using reliability diagrams and the expected calibration error ($ECE$) [52]. The structures are grouped by quantiles of their predicted probabilities. The intended bins contain approximately equal numbers of structures. We remove duplicate boundaries, keep ties together, and omit empty bins. Reliability diagrams compare each bin’s mean predicted probability with its observed damage fraction. $ECE$ summarizes the absolute gaps:

$$ECE = \sum_{b=1}^{B}\frac{|N_b|}{N}|\overline{p}_b - \overline{y}_b| \tag{15}$$

where $B$ is the number of nonempty bins, $N_b$ is the number of structures in bin $b$, and $N$ is the total number of evaluated structures. Within bin $b$, $\overline{p}_b$ is the sum of predicted probabilities divided by $N_b$ and $\overline{y}_b$ is the number of damaged structures divided by $N_b$. Each bin contributes in proportion to its sample size.

In this study, ten nominal bins are used when selecting a calibration method and when evaluating the within-incident testing subset or the pooled held-out incidents. For an individual held-out incident, the sample size is divided by 50, rounded down, and limited the bin count to between three and ten. This gives six bins for Borel and ten each for North Complex and Mountain. Lower $ECE$ values indicate closer agreement between predicted probabilities and observed damage frequencies. $ECE$ depends on the bin boundaries, and averaging within bins can conceal local errors.

# 5. Results

## 5.1 Model Performance

Table 5 summarizes the classification and discrimination performance of the five candidate algorithms on the within-incident testing subset using uncalibrated damage probabilities. XGBoost achieves the highest performance across all evaluation metrics, with an accuracy of 0.786, a weighted F1-score of 0.784, a ROC-AUC of 0.883, and a PR-AUC of 0.874. CatBoost exhibits comparable performance, followed by the random forest and extra trees algorithms. Logistic regression yields the lowest performance among the candidate algorithms.

Table 5: Classification and discrimination performance of the candidate machine learning models on the within-incident testing subset using uncalibrated damage probabilities. Threshold-dependent metrics are calculated using a classification threshold of 0.5. Note that higher values indicate better performance for all five metrics.

| Classifier | Accuracy | Weighted Precision | Weighted F1-score | ROC-AUC | PR-AUC |
| --- | --- | --- | --- | --- | --- |
| **XGBoost** | **0.786** | **0.799** | **0.784** | **0.883** | **0.874** |
| CatBoost | 0.774 | 0.792 | 0.771 | 0.874 | 0.864 |
| Random Forest | 0.726 | 0.746 | 0.722 | 0.829 | 0.811 |
| Extra Trees | 0.692 | 0.732 | 0.682 | 0.821 | 0.816 |
| Logistic Regression | 0.658 | 0.702 | 0.643 | 0.766 | 0.732 |
| Random Guess | 0.504 | 0.504 | 0.504 | 0.505 | 0.487 |

The superior performance of the tree-based ensemble models relative to logistic regression suggests that nonlinear relationships and interactions among building characteristics, fire exposure proxies, and environmental conditions contribute to predicting structure damage. Furthermore, the higher discrimination performance of the two gradient boosting algorithms relative to the other tree-based ensemble models demonstrates their effectiveness in distinguishing damaged and undamaged buildings within the testing dataset.

Figure 4 presents the corresponding confusion matrices, illustrating the distribution of classification errors at a probability threshold of 0.5. While these results provide insight into the binary classification capabilities of the candidate models, their ability to discriminate between damaged and undamaged buildings does not necessarily establish the reliability of the predicted damage probabilities. Moreover, because the training and testing subsets contain buildings from common wildfire incidents, these results primarily characterize predictive performance within previously encountered fire conditions. Further evaluation using independently held-out wildfire incidents is therefore necessary to assess model generalizability and the suitability of the predicted probabilities for probabilistic wildfire risk assessment.

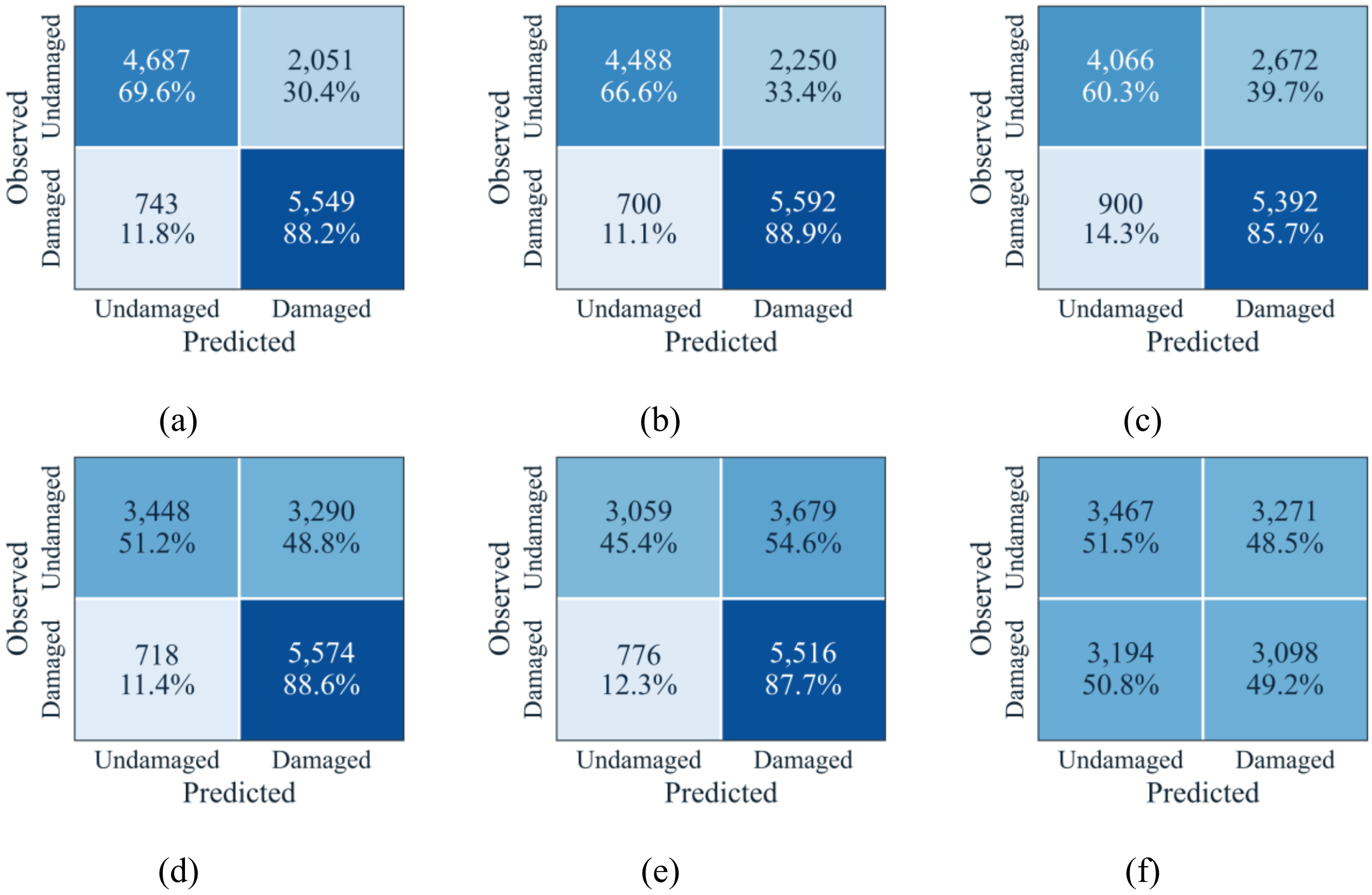

Figure 4: Confusion matrices for the five candidate machine learning models and the random-guess baseline on the within-incident testing subset using a classification threshold of 0.5: (a) XGBoost, (b) CatBoost, (c) Random forest, (d) Extra trees, (e) Logistic regression, and (f) Random guess.

Table 6 summarizes the classification and discrimination performance of the candidate models across the three independently held-out wildfire incidents. XGBoost achieves the highest accuracy (0.722), F1-score (0.721), and ROC-AUC (0.784), while CatBoost and logistic regression exhibit comparable performance. Notably, logistic regression achieves the highest weighted precision (0.732) and PR-AUC (0.785). Compared with the within-incident testing results, the differences in discrimination performance among the candidate algorithms become less pronounced. For example, the difference in ROC-AUC between XGBoost and logistic regression decreases from 0.117 to 0.003. One possible explanation for the smaller gap is variation in the distributions of building characteristics, meteorological conditions, and fire exposure across wildfire incidents. Within previously encountered incidents, the flexibility of tree-based ensembles allows them to capture nonlinear relationships and interactions among predictors that characterize local variations in structure damage. Across independent incidents, broader relationships between the predictors and damage outcomes may become more influential, allowing simpler models such as logistic regression to achieve competitive performance. Nevertheless, the consistently strong classification and discrimination performance of XGBoost across both evaluation settings supports its further consideration for structure-level damage probability assessment.

Table 6: Classification and discrimination performance of the candidate models across the pooled held-out wildfire incidents using uncalibrated damage probabilities. Threshold-dependent metrics are calculated using a classification threshold of 0.5.

| Classifier | Accuracy | Weighted Precision | Weighted F1-score | ROC-AUC | PR-AUC |
|---|---|---|---|---|---|
| **XGBoost** | **0.722** | 0.726 | **0.721** | **0.784** | 0.776 |
| CatBoost | 0.719 | 0.724 | 0.718 | 0.781 | 0.776 |
| Random Forest | 0.635 | 0.701 | 0.609 | 0.782 | 0.782 |
| Extra Trees | 0.624 | 0.701 | 0.591 | 0.769 | 0.773 |
| Logistic Regression | 0.717 | **0.732** | 0.715 | 0.782 | **0.785** |
| Random Guess | 0.507 | 0.508 | 0.507 | 0.510 | 0.526 |

Given the intended application of the damage probability assessment in probabilistic risk assessment, the numerical accuracy and calibration of the predicted damage probabilities are further evaluated using the Brier score ($BS$), Brier skill score ($BSS$), and expected calibration error ($ECE$). Table 7 and Table 8 list these metrics for the within-incident testing subset and pooled held-out incidents, respectively. Both tables also report the mean predicted damage probability, calculated as the arithmetic average of the predicted probabilities across all structures in the corresponding evaluation set. Comparison with the observed damage fraction provides an indication of the direction and magnitude of aggregate prediction bias.

For the within-incident testing subset, XGBoost achieves the lowest $BS$ (0.148) and $ECE$ (0.082), followed by CatBoost. Across the three held-out incidents, logistic regression achieves the lowest $BS$ (0.200) and $ECE$ (0.109), while XGBoost and CatBoost exhibit comparable probability accuracy. The competitive performance of logistic regression may be partly attributed to its linear formulation in log-odds space. The simpler additive structure of logistic regression may have reduced sensitivity to incident-specific interactions in these three fires. All five models have mean predicted probabilities below the pooled damage fraction of 0.517. These findings highlight the complementary roles of discrimination and probability calibration in probabilistic wildfire risk assessment and motivate the investigation of calibration techniques to further improve the accuracy of structure-level damage probability estimates across independent wildfire incidents.

Table 7: Probability accuracy and calibration of the candidate models on the within-incident testing subset using uncalibrated damage probabilities. ↓/↑ indicates lower or higher value corresponds to better performance.

| Classifier | Mean predicted probability | BS↓ | BSS↑ | ECE↓ |
|---|---|---|---|---|
| **XGBoost** | 0.565 | **0.148** | **0.409** | **0.082** |
| CatBoost | 0.580 | 0.157 | 0.372 | 0.099 |
| Random Forest | 0.596 | 0.184 | 0.262 | 0.113 |
| Extra Trees | 0.611 | 0.193 | 0.226 | 0.132 |
| Logistic Regression | 0.616 | 0.217 | 0.131 | 0.133 |
| Random Guess | 0.495 | 0.331 | -0.325 | 0.248 |

Table 8: Probability accuracy and calibration of the candidate models across the pooled held-out wildfire incidents using uncalibrated damage probabilities. ↓/↑ indicates lower or higher value corresponds to better performance.

| Classifier | Mean predicted probability | BS↓ | BSS↑ | ECE↓ |
| --- | --- | --- | --- | --- |
| XGBoost | 0.419 | 0.205 | 0.179 | 0.117 |
| CatBoost | 0.396 | 0.205 | 0.180 | 0.121 |
| Random Forest | 0.360 | 0.222 | 0.111 | 0.157 |
| Extra Trees | 0.360 | 0.227 | 0.091 | 0.157 |
| **Logistic Regression** | 0.408 | **0.200** | **0.199** | **0.109** |
| Random Guess | 0.498 | 0.328 | -0.312 | 0.244 |

XGBoost is selected for further investigation based on its overall performance across the two evaluation settings. Within the testing incidents, XGBoost achieves the highest classification and discrimination performance and the lowest probability estimation errors. Across the independently held-out incidents, it retains the highest accuracy, F1-score, and ROC-AUC, while its Brier score (0.205) remains close to that of logistic regression (0.200). Furthermore, XGBoost consistently ranks first among the candidate algorithms in the training cross-validation, regardless of whether model selection is based on the F1-score, or Brier score. These results, together with its ability to capture nonlinear relationships and interactions among building characteristics, fire exposure proxies, and environmental conditions, support the selection of XGBoost for subsequent probability calibration and model interpretation.

The discrimination performance of the selected XGBoost model is further illustrated by the receiver operating characteristic and precision-recall curves in Figure 5. The ROC-AUC and PR-AUC decrease from 0.883 and 0.874 for the within-incident testing subset to 0.784 and 0.776 for the pooled held-out incidents, respectively. This reduction reflects the greater difficulty of transferring learned relationships across wildfire incidents characterized by different environmental conditions, building inventories, and damage distributions. Nevertheless, the pooled discrimination performance indicates that the model retains predictive information when applied to previously unseen incidents.

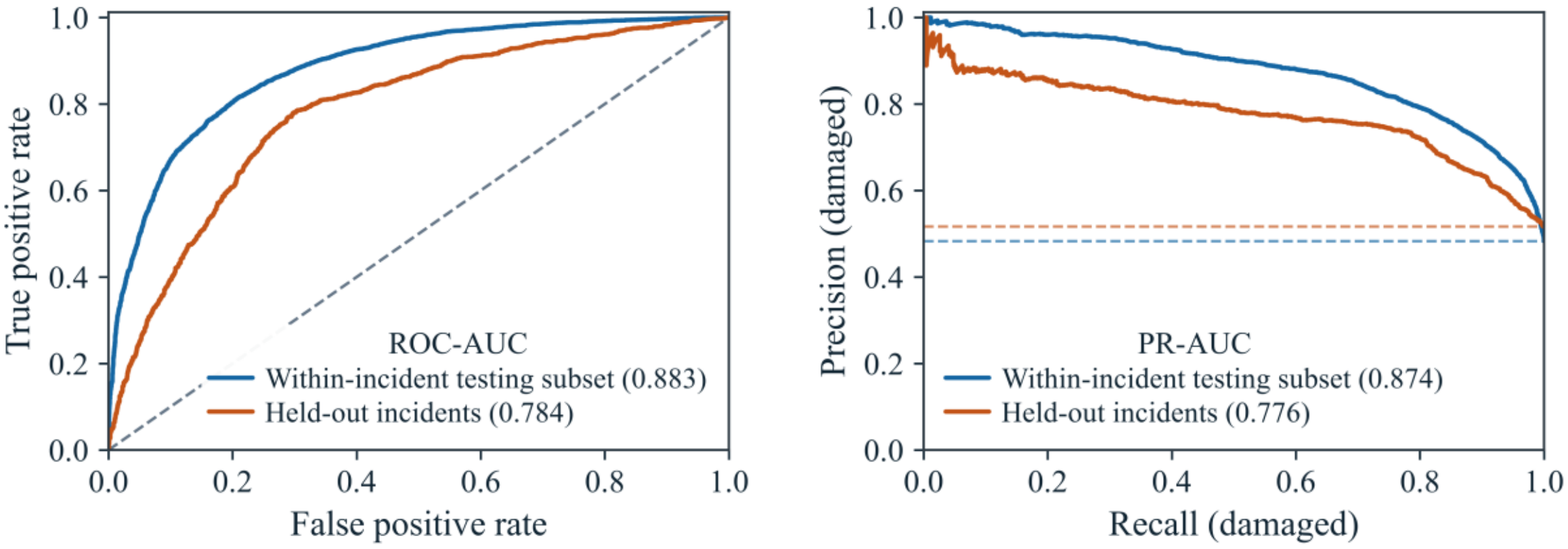

(a) (b)

Figure 5: Discrimination performance of the selected XGBoost model on the within-incident testing subset and pooled held-out incidents: (a) receiver operating characteristic curves and (b) precision–recall curves.

Figure 6 illustrates the tradeoff between classification accuracy and coverage as a function of uncalibrated prediction confidence, defined as the maximum of the predicted damage and no-damage probabilities. At a confidence threshold of 0.80, classification accuracy increases from 0.786 to 0.898 for the within-incident testing subset and from 0.722 to 0.785 for the pooled held-out incidents, while retaining 56.7% and 59.0% of the buildings, respectively. Increasing the threshold to 0.90 further increases accuracy to 0.932 and 0.791, respectively, but reduces coverage to 33.7% and 39.5%. The improvement in classification accuracy is considerably smaller for the held-out incidents, further highlighting the challenges associated with model transferability.

While confidence-based screening may benefit applications requiring binary damage classifications, probabilistic wildfire risk assessment requires consideration of the full range of predicted damage probabilities, including those associated with greater classification uncertainty. Accordingly, predictions for all structures are retained for subsequent analyses. Since classification confidence alone does not establish the reliability of the predicted probabilities, the following section examines the effectiveness of probability calibration in improving the agreement between predicted damage probabilities and observed damage frequencies across independent wildfire incidents.

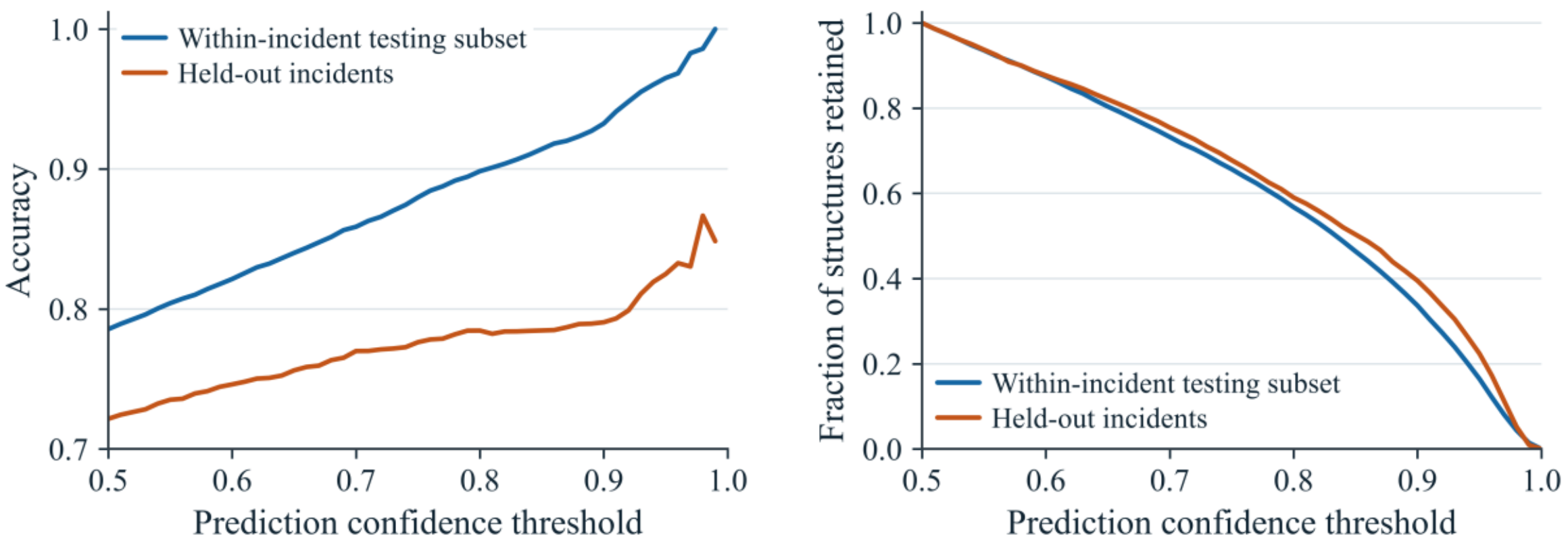

(a) (b)

Figure 6: Accuracy-coverage tradeoff for the selected XGBoost model as a function of prediction-confidence threshold: (a) classification accuracy and (b) fraction of buildings retained.

## 5.2 Probability Calibration

Leave-one-incident-out predictions generated for the 13 incident groups, comprising 38,994 buildings, reveal substantial variability in predictive discrimination and probability accuracy across wildfire incidents. The median incident-specific ROC-AUC is 0.584, indicating limited discrimination between damaged and undamaged buildings within individual unseen incidents. Considerable differences are also observed between predicted and observed damage fractions. For example, the model substantially overpredicts damage for the Bridge Fire, with a mean predicted probability of 0.400 compared with an observed damage fraction of 0.089. Conversely, the model underpredicts damage for the Eaton and Palisades fires, with mean predicted probabilities of 0.454 and 0.565 compared with observed damage fractions of 0.576 and 0.651, respectively. These results highlight the challenges associated with transferring damage probability predictions across wildfire incidents and motivate the investigation of probability calibration.

Following the procedure described in Section 4.3, the incident-level evaluation of the two calibration methods yields nearly identical average $ECE$ values for isotonic regression (0.2175) and Platt scaling (0.2177). Based on its marginally lower average $ECE$ among the two calibration methods, isotonic regression is retained for further investigation. A common calibration function is subsequently fitted using all prediction-outcome pairs, and its effectiveness is evaluated using the three independently held-out wildfire incidents.

Table 9 summarizes the probability accuracy and calibration metrics before and after isotonic calibration. For the pooled held-out incidents, calibration reduces the $BS$ from 0.205 to 0.193 and the $ECE$ from 0.117 to 0.074, while increasing the $BSS$ from 0.179 to 0.228. The mean predicted damage probability increases from 0.419 to 0.447, narrowing the difference between the predicted and observed damage fractions (0.517).

The incident-specific results in Table 9 and the reliability diagrams in Figure 7 illustrate the improvements in probability reliability achieved through calibration, as well as the variability in its effectiveness across wildfire incidents. The most pronounced improvement is observed for the Mountain Fire, where the $ECE$ decreases from 0.167 to 0.061 and the mean predicted damage probability increases from 0.066 to 0.199, bringing it closer to the observed damage fraction of 0.233. Similarly, for the Borel Fire, calibration reduces the $ECE$ from 0.090 to 0.049 and brings the mean predicted damage probability from 0.417 to 0.510, compared with an observed damage fraction of 0.506. For the North Complex Fire, $BS$ remains nearly unchanged, while the $ECE$ increases from 0.086 to 0.112. These findings suggest that the effectiveness of a common calibration function depends on the distribution of predicted probabilities and the direction and magnitude of the initial prediction bias within each incident. Consequently, improvements in aggregate probability accuracy may be accompanied by increased prediction bias for individual incidents.

Table 9: Probability accuracy before and after isotonic calibration of XGBoost.

| Set | Output | Observed damage fraction | Mean predicted probability | BS↓ | BSS↑ | ECE↓ |
| --- | --- | --- | --- | --- | --- | --- |
| Pooled held-out | Uncalibrated | 0.517 | 0.419 | 0.205 | 0.179 | 0.117 |
| | Calibrated | 0.517 | 0.447 | 0.193 | 0.228 | 0.074 |
| North Complex | Uncalibrated | 0.752 | 0.710 | 0.196 | -0.052 | 0.086 |
| | Calibrated | 0.752 | 0.640 | 0.194 | -0.044 | 0.112 |
| Borel | Uncalibrated | 0.506 | 0.417 | 0.253 | -0.011 | 0.090 |
| | Calibrated | 0.506 | 0.510 | 0.242 | 0.030 | 0.049 |
| Mountain | Uncalibrated | 0.233 | 0.066 | 0.205 | -0.149 | 0.167 |
| | Calibrated | 0.233 | 0.199 | 0.179 | -0.004 | 0.061 |

Table 10 summarizes the classification and discrimination performance before and after calibration. Using the calibrated classification threshold of 0.5051, the pooled classification accuracy and weighted F1-score increase from 0.722 and 0.721 to 0.738 and 0.738, respectively. The proportion of correctly identified damaged structures also increases from 67.4% to 75.3%. These improvements reflect the combined effects of probability calibration and classification threshold selection. As isotonic regression preserves the ordering of predicted probabilities while allowing ties, its influence on predictive discrimination is relatively small. Accordingly, The pooled ROC-AUC remains 0.784 to three decimal places, while PR-AUC decreases from 0.776 to 0.769.

Overall, isotonic calibration improves the probability accuracy and reliability of XGBoost predictions across the pooled held-out incidents while largely preserving predictive discrimination. These improvements are particularly relevant to probabilistic wildfire risk assessment, where the magnitude of individual damage probabilities directly influences estimates of aggregate damage and associated losses. For example, summing the predicted damage probabilities across the 1,422 structures affected by the Mountain Fire yields an expected number of damaged structures of approximately 94 before calibration and 283 after calibration, closely approximating the observed count of 331. This example illustrates the practical value of probability calibration in supporting community-level wildfire risk assessment.

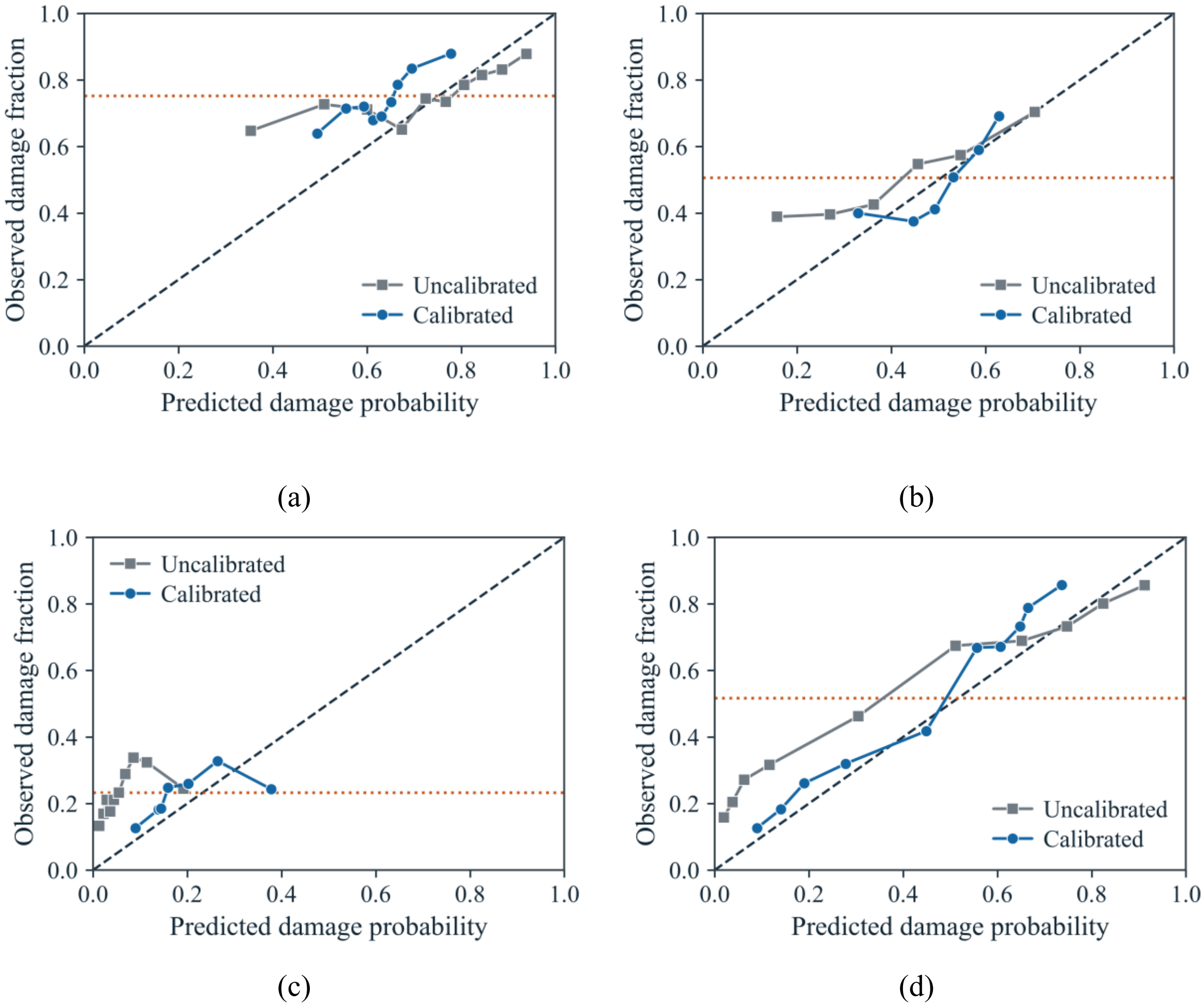

Figure 7: Reliability diagrams for uncalibrated and isotonic-calibrated XGBoost probabilities for (a) North Complex, (b) Borel, (c) Mountain, and (d) the pooled held-out incidents. The diagonal line denotes perfect calibration. The horizontal dotted line marks the observed damage fraction in each panel.

Table 10: Classification and discrimination performance of the XGBoost model before and after isotonic calibration. Classification thresholds of 0.5 and 0.5051 are adopted for uncalibrated and calibrated probabilities, respectively.

| Set | Output | Accuracy | Weighted Precision | Weighted F1-score | ROC-AUC | PR-AUC |
| --- | --- | --- | --- | --- | --- | --- |
| Pooled held-out | Uncalibrated | 0.722 | 0.726 | 0.721 | 0.784 | 0.776 |
| | Calibrated | 0.738 | 0.738 | 0.738 | 0.784 | 0.769 |
| North Complex | Uncalibrated | 0.708 | 0.664 | 0.679 | 0.604 | 0.823 |
| | Calibrated | 0.741 | 0.671 | 0.673 | 0.604 | 0.818 |
| Borel | Uncalibrated | 0.587 | 0.600 | 0.575 | 0.624 | 0.633 |
| | Calibrated | 0.596 | 0.597 | 0.595 | 0.625 | 0.626 |
| Mountain | Uncalibrated | 0.768 | 0.822 | 0.668 | 0.586 | 0.279 |
| | Calibrated | 0.766 | 0.647 | 0.667 | 0.583 | 0.276 |

## 5.3 Model Interpretability and Feature Contributions

SHAP (SHapley Additive exPlanations) values [23] are used to examine the relationships learned by the selected XGBoost model and quantify the contributions of individual predictors to the uncalibrated log odds of damage. SHAP provides an additive feature-attribution framework grounded in cooperative game theory, in which the model output for an individual observation is decomposed into a baseline value and feature-specific contributions. For the XGBoost model considered in this study, the decomposition is performed on the raw log-odds scale as

$$\ln(\frac{p_i}{1-p_i}) = \varphi_0 + \sum_{k=1}^{18} \varphi_{ik} \tag{16}$$

where $p_i$ is damage probability predicted by the model for building $i$, $\varphi_0$ is the baseline model output, and $\varphi_{ik}$ is the contribution of predictor $k$ to the predicted log odds of damage for building $i$, with positive values corresponding to a higher predicted damage probability. We sum the contributions of all binary indicators for each categorical predictor. A positive contribution raises the log odds relative to the baseline. These values describe the fitted model and cannot establish causal effects.

SHAP values are employed for both global and local model interpretation. Global interpretation examines the relative contributions of predictors across the evaluation dataset, while local interpretation examines the contributions of individual predictors to structure-specific predictions. These analyses provide insight into the extent to which the relationships learned by the model are consistent with physical understanding of structure damage in WUI fires.

### *5.3.1 Global Feature Importance*

The global importance of predictor $k$ is quantified by its mean absolute SHAP value as follows.

$$I_k = \sum_{i=1}^{N} \frac{1}{N} |\phi_{ik}| \tag{17}$$

where $N$ is the number of buildings in the evaluation dataset.

Figure 8 presents the relative importance of the 18 predictors for the within-incident testing subset comprising 13,030 buildings. The analysis is performed using the raw output of the XGBoost model trained on the development training subset, prior to probability calibration.

Wind gust speed exhibits the largest mean absolute SHAP value (1.236), followed by vent screening (0.475), terrain slope (0.364), 10-hour dead-fuel moisture content (0.353), and construction year (0.222). Patio or carport condition also exhibits a notable contribution (0.191). These rankings indicate that the model relies on both environmental conditions and building vulnerability characteristics in estimating damage probabilities, with wind gust speed exhibiting a substantially greater contribution than the remaining predictors.

Among the six physically informed exposure proxies, building radiation exhibits the largest mean absolute SHAP value (0.169), followed by building ember (0.138), vegetation ember (0.128), and vegetation radiation (0.089). Building and vegetation flame contact proxies exhibit comparatively smaller contributions, with mean absolute SHAP values of 0.045 and 0.038, respectively. These results indicate that the fitted model assigns greater predictive importance to the proposed radiation and ember exposure proxies than to the flame contact proxies. However, these relative contributions do not quantify the physical importance of the corresponding exposure mechanisms in causing structure damage.

The SHAP summary in Figure 9 complements the global importance rankings by illustrating the direction, magnitude, and variability of feature contributions across individual buildings. The distributions reveal how the contributions of individual predictors vary across the evaluation dataset.

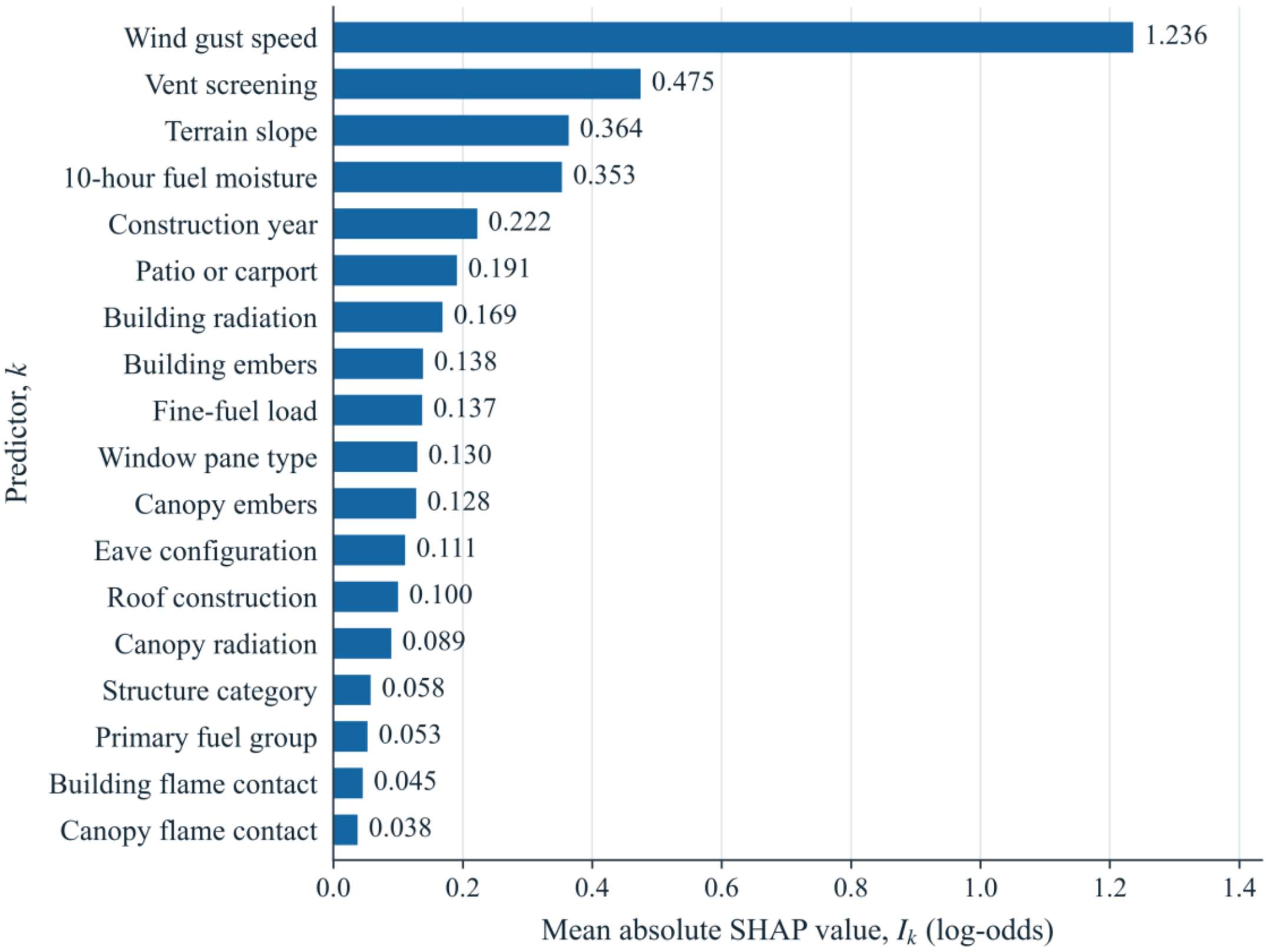

Figure 8: Global feature importance of the XGBoost model for the within-incident testing subset (13,030 buildings) quantified using mean absolute SHAP values on the raw log-odds scale.

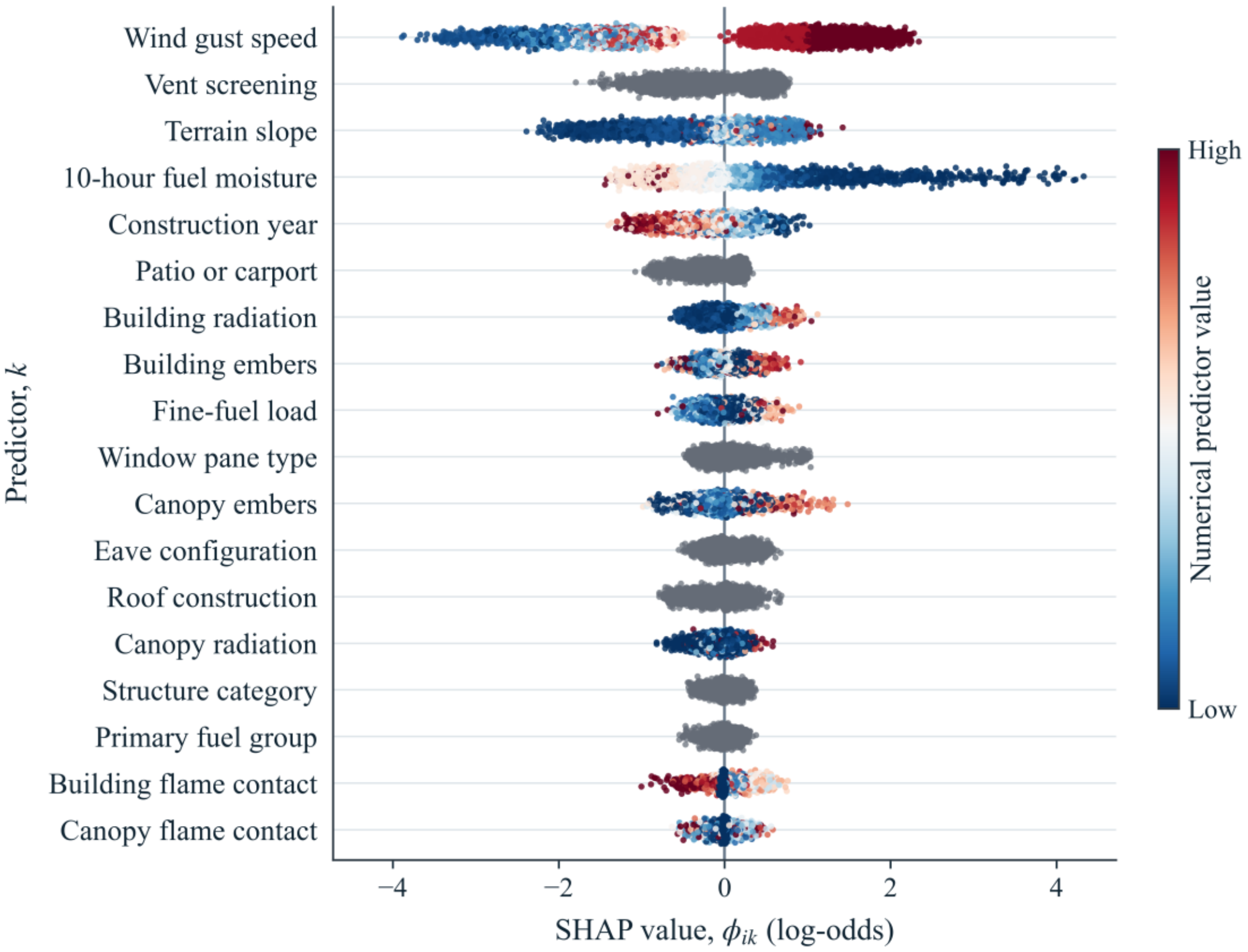

Figure 9: Distribution of SHAP values for individual predictors of the XGBoost model across the within-incident testing subset. Each point represents an individual building. Colors indicate the relative values of numerical predictors, while categorical predictors are represented in gray. SHAP values are expressed on the raw log-odds scale.

### *5.3.2 Weather and Site Features*

The SHAP dependence plots in Figure 10 illustrate the relationships between weather and site characteristics and their contributions to the model output. Higher wind gust speeds are generally associated with more positive SHAP values, whereas higher dead-fuel moisture contents are associated with more negative contributions. The observed trends are consistent with the monotonic constraints imposed on the model predictions. The dependence plots therefore primarily reveal the magnitude, nonlinearity, and variability of the learned contributions rather than independently establishing their direction.

Terrain slope exhibits a nonlinear relationship with the model output. Low slopes are generally associated with negative SHAP contributions, whereas moderate and steep slopes tend to exhibit slightly positive contributions, with considerable variability among buildings. This variability may reflect interactions between terrain, meteorological conditions, fuel characteristics, and the spatial arrangement of potential fire sources. Although slope influences fire spread and heat transfer, the adopted scalar slope descriptor does not account for its orientation relative to the wind, direction of fire spread, or target building.

Fine-fuel load also exhibits a nonlinear relationship, with larger values generally associated with modest positive contributions. The primary fuel groups exhibit distinct SHAP distributions, with timber understory generally associated with negative contributions and grass and grass-shrub fuels associated with positive contributions. The remaining fuel groups exhibit contributions predominantly concentrated near zero. These relationships may reflect differences in fuel-bed characteristics and their influence on fire behavior, as well as correlations with other environmental and building characteristics. They should therefore be interpreted as associations learned from the evaluated dataset rather than a general ranking of fuel types according to their potential to cause structure damage.

$I_k = 0.353$

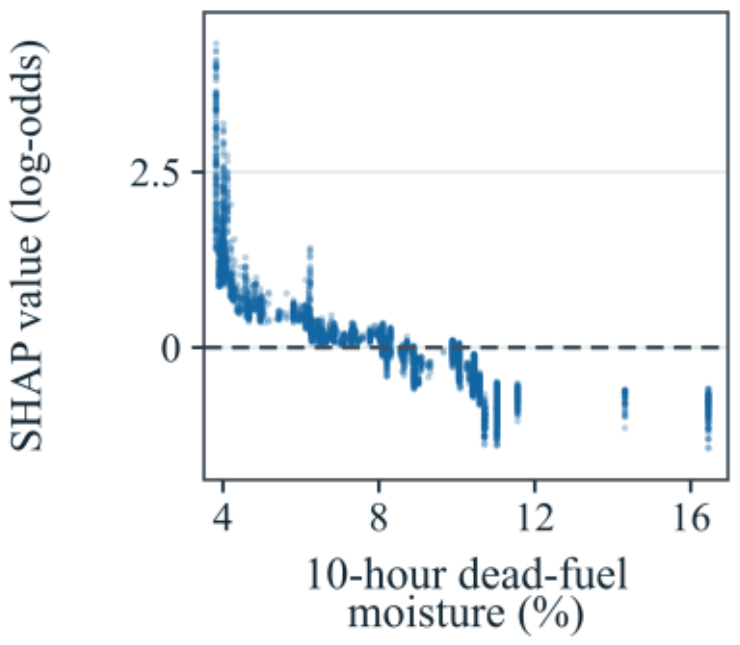

(a)

$I_k = 1.236$

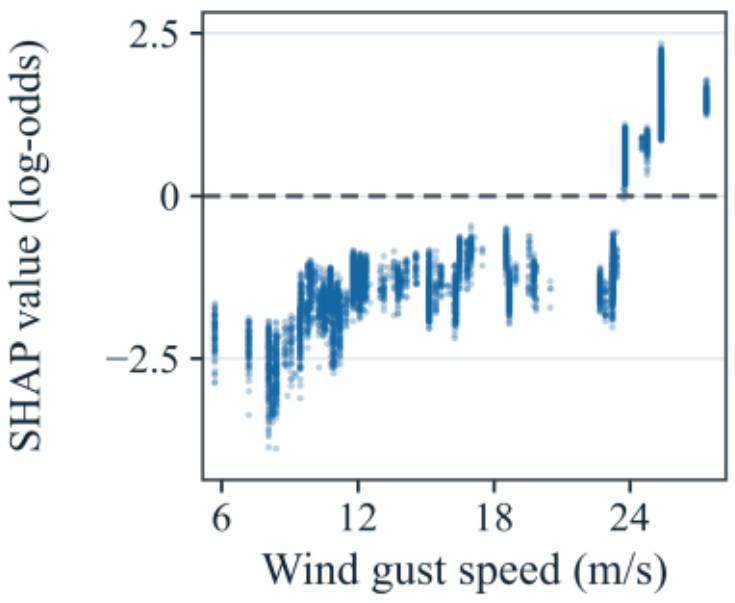

(b)

$I_k = 0.364$

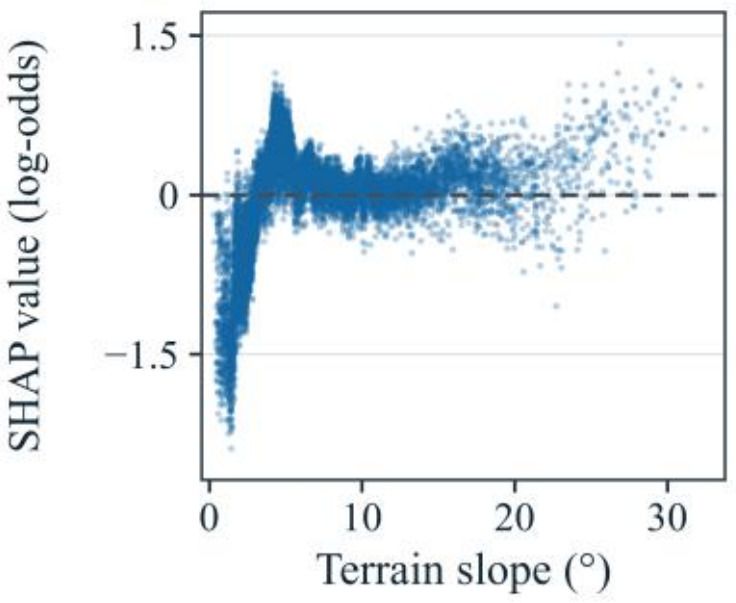

(c)

$I_k = 0.137$

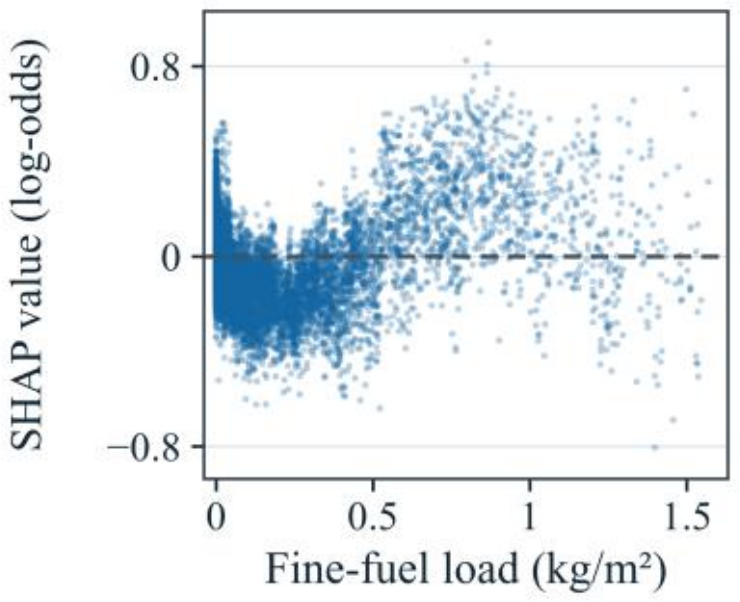

(d)

$I_k = 0.053$

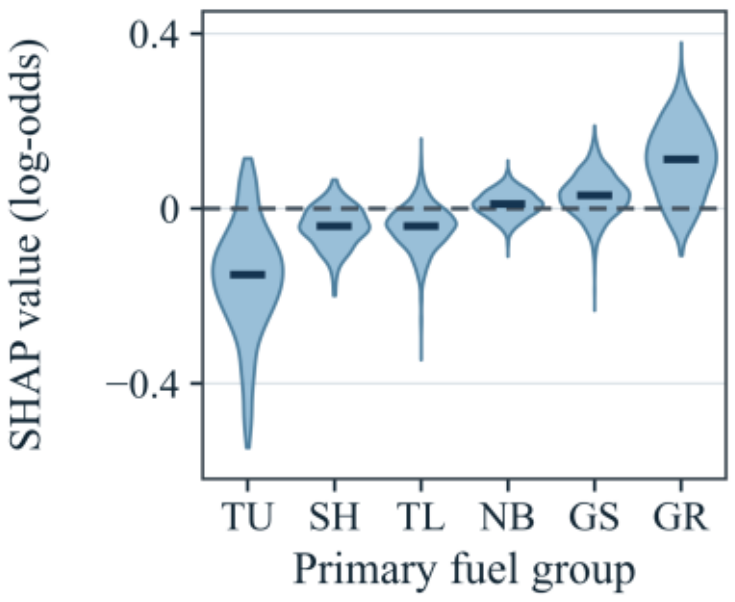

(e)

Figure 10: SHAP dependence and distributions for weather and site characteristics: (a) 10-hour dead-fuel moisture content (%), (b) wind gust speed (m/s), (c) terrain slope (degrees), (d) fine-fuel load ($kg/m^2$), and (e) primary fuel group. SHAP values are expressed on the raw log-odds scale. TU = timber understory; SH = shrub; TL = timber litter; NB = non-burnable; GS = grass-shrub; GR = grass.

### *5.3.3 Fire Exposure Proxies*

Figure 11 shows the SHAP dependence relationships for the six physically informed exposure proxies representing potential flame contact, radiative heating, and ember exposure from neighboring buildings and vegetation. The relationships exhibit varying degrees of nonlinearity and variability, reflecting the different ways in which the model utilizes the proposed exposure representations.

Both building- and vegetation-related ember proxies exhibit predominantly increasing relationships with their SHAP contributions. Larger proxy values, representing greater potential ember exposure from upwind sources, are generally associated with more positive contributions to the model output. These relationships are consistent with the anticipated influence of surrounding combustible sources and wind-driven firebrand transport on structure ignition. The variability in SHAP contributions among buildings with similar proxy values may reflect interactions with building vulnerability, meteorological conditions, and other exposure characteristics.

Among the radiation proxies, building radiation exhibits a more pronounced positive relationship with the model output than vegetation radiation. Increasing building radiation values are generally associated with increasing SHAP contributions, particularly at low to moderate proxy values, while greater variability is observed at higher values. Vegetation radiation exhibits a weaker and less systematic relationship. These differences may reflect the distinct characteristics of potential radiative sources, differences in the geometric representation of buildings and vegetation, and limitations of the adopted radiation proxies.

The flame contact proxies exhibit comparatively smaller contributions and more heterogeneous relationships. The building flame proxy shows increasing SHAP contributions at intermediate values, followed by greater variability and generally less positive contributions at higher values. The vegetation flame proxy exhibits an overall increasing tendency. Although these relationships indicate that the model utilizes information on nearby potential flame sources, the relatively small contributions may also reflect the restrictive spatial criteria adopted for constructing the flame contact proxies.

Overall, the learned relationships are generally consistent with the anticipated influence of surrounding combustible sources on structure damage. Nevertheless, the proposed proxies characterize potential exposure rather than realized flame contact, radiative heat flux, or ember deposition. Their relative SHAP contributions therefore reflect the predictive information captured by the adopted exposure representations, rather than the relative physical importance of the corresponding damage mechanisms.

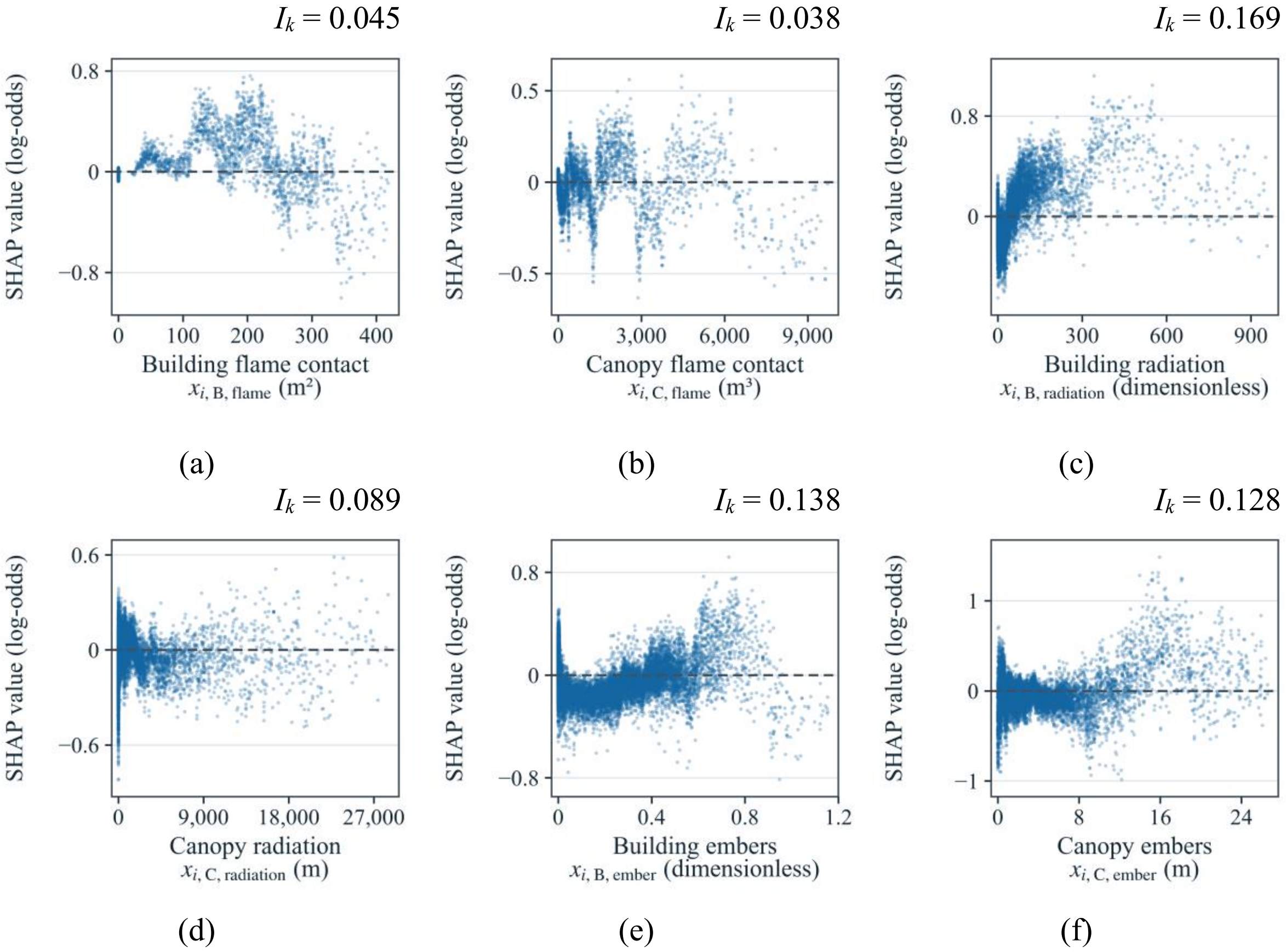

Figure 11: SHAP dependence plots for the fire exposure proxies: (a) building flame contact, (b) vegetation flame contact, (c) building radiation, (d) vegetation radiation, (e) building ember exposure, and (f) vegetation ember exposure. Each point represents a building in the within-incident testing subset. SHAP values are expressed on the raw log-odds scale.

### *5.3.4 Building Vulnerability Characteristics*

Figure 12 presents the SHAP distributions for the seven building attributes representing different aspects of structural vulnerability. Among these predictors, vent screening exhibits the largest contribution to the model output. Buildings with vent-screen openings larger than 1/8 in. generally exhibit substantially more positive SHAP contributions than those with openings smaller than or equal to 1/8 in. This relationship is consistent with the role of vent screening in limiting ember intrusion through building openings. However, the distribution of vent-screen categories varies considerably across wildfire incidents. For example, the Eaton and Palisades fires account for 78.1% of buildings with larger mesh openings and 51.7% of those with smaller openings in the testing subset. Consequently, the observed differences in SHAP values may partly reflect incident-specific exposure conditions and correlations with other building attributes. These results should therefore be interpreted as associations learned from the available data, and caution is warranted in attributing the observed differences solely to vent-screen opening size.

Construction year also exhibits considerable influence on model predictions. Buildings constructed during the early twentieth century generally exhibit more positive SHAP contributions than more recently constructed buildings. Construction year may serve as an indirect indicator of differences in construction practices, building codes, material deterioration, and the adoption of fire-resistant design measures. However, it does not explicitly characterize the current condition, maintenance history, or retrofitting of individual buildings.

Several building-envelope and attachment-related characteristics exhibit distinct SHAP distributions across their respective categories. Combustible patio or carport configurations generally exhibit more positive contributions than noncombustible configurations. Similarly, single-pane windows and unenclosed eaves tend to exhibit more positive contributions than multi-pane windows and enclosed eaves, respectively. These relationships are broadly consistent with the anticipated influence of combustible attachments, window vulnerability, and building-envelope configurations on structure ignition and damage.

Among the roof categories, wood and metal roofs exhibit comparatively more positive SHAP contributions. While the relationship for wood roofs is consistent with their combustible nature, the relationship for metal roofs is less straightforward and may reflect other building characteristics, roof assembly configurations, or differences in exposure conditions. These relationships should also be interpreted in light of the unequal representation of roof categories in the full dataset. For example, wood roofs account for only 328 buildings, corresponding to 0.70% of the dataset (Appendix Table A3).

Structure category also exhibits distinct SHAP distributions, with multi-residential and commercial buildings generally showing more negative contributions than single-residence buildings and other smaller structures. These differences may reflect variations in construction materials, building geometry, occupancy-related design requirements, and surrounding exposure conditions.

Overall, the results indicate that the model captures distinct associations between building characteristics and observed damage outcomes, several of which are consistent with established physical understanding of structure vulnerability in WUI fires. However, the learned relationships may also reflect correlations among building attributes, exposure conditions, and wildfire incidents. Consequently, the SHAP distributions should not be interpreted as isolated causal effects of individual building characteristics or as direct measures of the effectiveness of building-level mitigation measures.

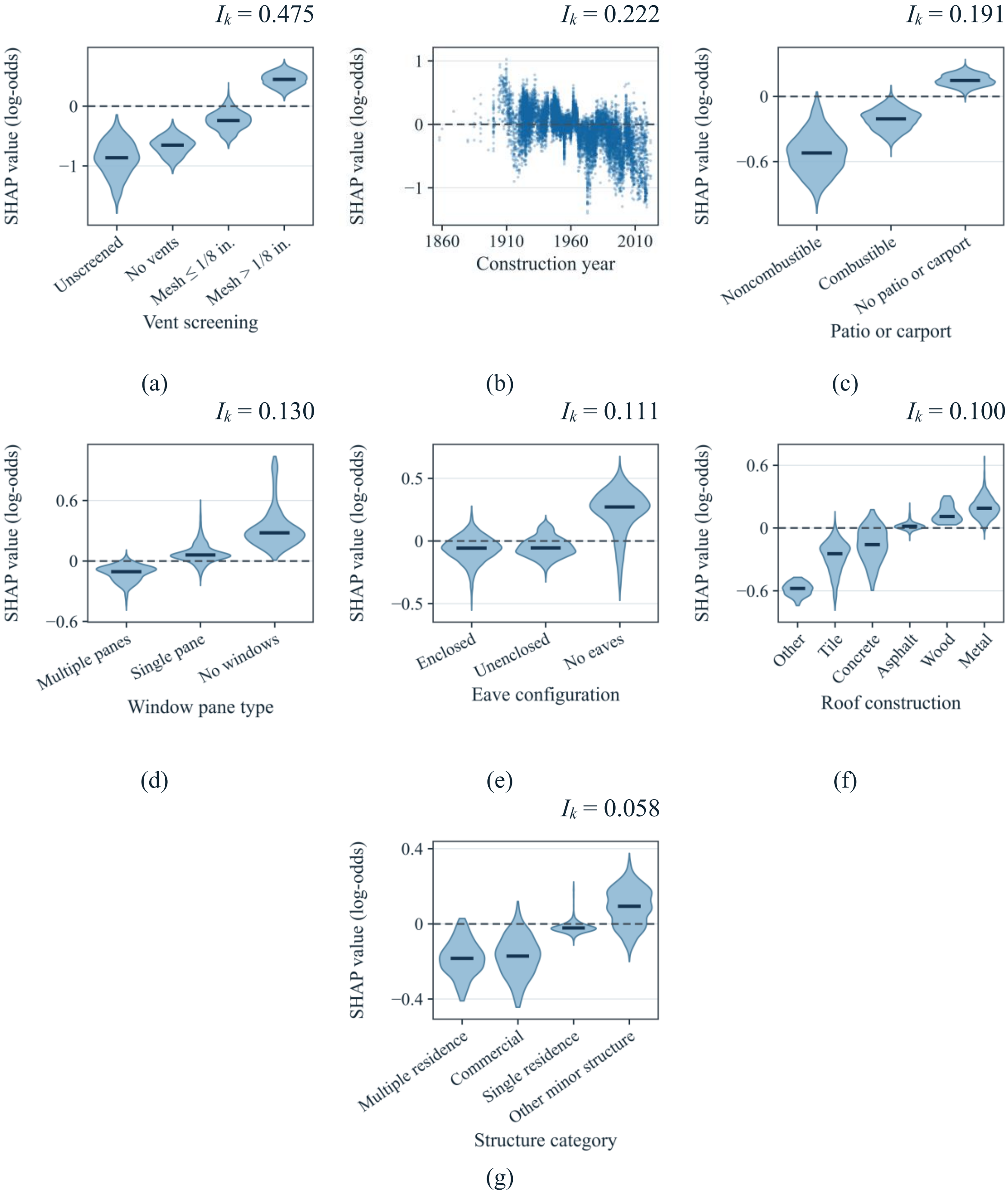

Figure 12: SHAP distributions for building vulnerability characteristics: (a) vent screening, (b) construction year, (c) patio or carport condition, (d) window pane type, (e) eave configuration, (f) roof construction, and (g) structure category. SHAP values are expressed on the raw log-odds scale. Markers within the violin plots indicate median values.

## 5.4 Marshall Fire Case Study: Model Transferability and Sensitivity to Building Attributes

The 2021 Marshall Fire in Boulder County, Colorado, is considered as a supplementary case study to investigate model application beyond the geographic domain and building inventory used for its development. The analytical sample comprises 1,053 residential buildings [53], all classified as damaged according to the binary damage-state definition adopted in this study. The analysis therefore focuses on the sensitivity of predicted damage probabilities to uncertain building attributes and the ability of the model to identify observed damaged buildings under alternative attribute assignments. The absence of undamaged buildings precludes a comprehensive assessment of predictive discrimination and probability calibration.

The analysis employs the XGBoost deployment model refitted using all 46,900 California building records. The previously established isotonic calibration function and classification threshold of 0.5051 are retained. Building footprints, meteorological conditions, terrain characteristics, surface fuels, and fire exposure proxies are obtained following the procedures described in Section 3. The estimated 10-hour dead-fuel moisture content ranges from 10.7% to 12.4% based on the ERA5-Land data, while a wind gust speed of 26.1 m/s is a station-derived weather observation and assigned to all buildings. Most numerical predictors fall within the corresponding ranges of the full California dataset, summarized in Appendix Table A4.

The Marshall survey records attributes using yes/no observations rather than the DINS categories. Differences in the representation of building attributes between the Marshall Fire survey and the DINS database introduce additional uncertainty in model application. To investigate the sensitivity of model predictions to these discrepancies, alternative attribute-mapping scenarios are considered. All buildings are assigned to the single-residence category. Fire-resistant roofs are mapped to alternative non-wood roof categories based on category-specific damage fractions in the California reference dataset, while non-fire-resistant roofs are assigned to the wood category. Similarly, vent visibility observations are mapped to plausible DINS vent categories. Alternative categories are assigned to unrecorded eave, window, and patio or carport attributes to construct lower and upper prediction scenarios. An intermediate scenario is obtained by averaging the predicted probabilities of the two scenarios, while a random scenario is generated by sampling from plausible attribute categories. Table A5 in Appendix A4 lists the DINS categories assigned to each Marshall survey response.

Table 11 summarizes the model predictions under the four attribute-mapping scenarios before and after probability calibration. The results reveal considerable sensitivity to the assumed building attributes. The mean uncalibrated damage probability ranges from 0.437 to 0.678 across the lower and upper scenarios, while the corresponding proportions of correctly identified damaged buildings range from 0.406 to 0.845.

Following calibration and application of the selected classification threshold, the proportion of correctly identified damaged buildings increases across all four scenarios, reaching 0.603, 0.835, 0.930, and 0.727 for the lower, intermediate, upper, and random scenarios, respectively. However, the improvement in damage identification does not consistently translate into improved probability accuracy. For example, under the upper scenario, calibration increases the proportion of identified damaged buildings from 0.845 to 0.930 while reducing the mean predicted damage probability from 0.678 to 0.621 and increasing the Brier score from 0.134 to 0.149.

Figure 13 illustrates the spatial distribution of correctly identified and missed damaged buildings under the lower and upper attribute-mapping scenarios. The differences between these scenarios highlight the influence of uncertain building attributes on structure-level damage predictions and the challenges associated with applying the damage probability model to inventories with different attribute definitions and levels of completeness.

Overall, the Marshall Fire case study illustrates the applicability of the computational workflow to a different geographic setting and highlights the sensitivity of damage predictions to building inventory uncertainties. However, the exclusive representation of damaged buildings limits the interpretation of the reported performance metrics. Comprehensive external validation requires a consistently labeled and representative inventory of both damaged and undamaged buildings, together with reliable characterization of their pre-fire attributes and exposure conditions.

Table 11: Sensitivity of predicted damage probabilities and damaged-building identification to alternative building attribute assignments for the 2021 Marshall Fire. All 1,053 buildings in the evaluation sample were classified as damaged in the survey. Classification thresholds of 0.5 and 0.5051 are adopted for the uncalibrated and calibrated probabilities, respectively.

| Scenario | Output | Mean predicted probability | Accuracy↑ | F1↑ | BS↓ | ECE↓ |
| --- | --- | --- | --- | --- | --- | --- |
| lower | uncalibrated | 0.437 | 0.406 | 0.578 | 0.355 | 0.563 |
| lower | calibrated | 0.515 | 0.603 | 0.752 | 0.247 | 0.485 |
| mid | uncalibrated | 0.558 | 0.643 | 0.783 | 0.226 | 0.442 |
| mid | calibrated | 0.568 | 0.835 | 0.910 | 0.194 | 0.432 |
| upper | uncalibrated | 0.678 | 0.845 | 0.916 | 0.134 | 0.322 |
| upper | calibrated | 0.621 | 0.930 | 0.964 | 0.149 | 0.379 |
| random | uncalibrated | 0.506 | 0.525 | 0.689 | 0.287 | 0.494 |
| random | calibrated | 0.547 | 0.727 | 0.842 | 0.216 | 0.453 |

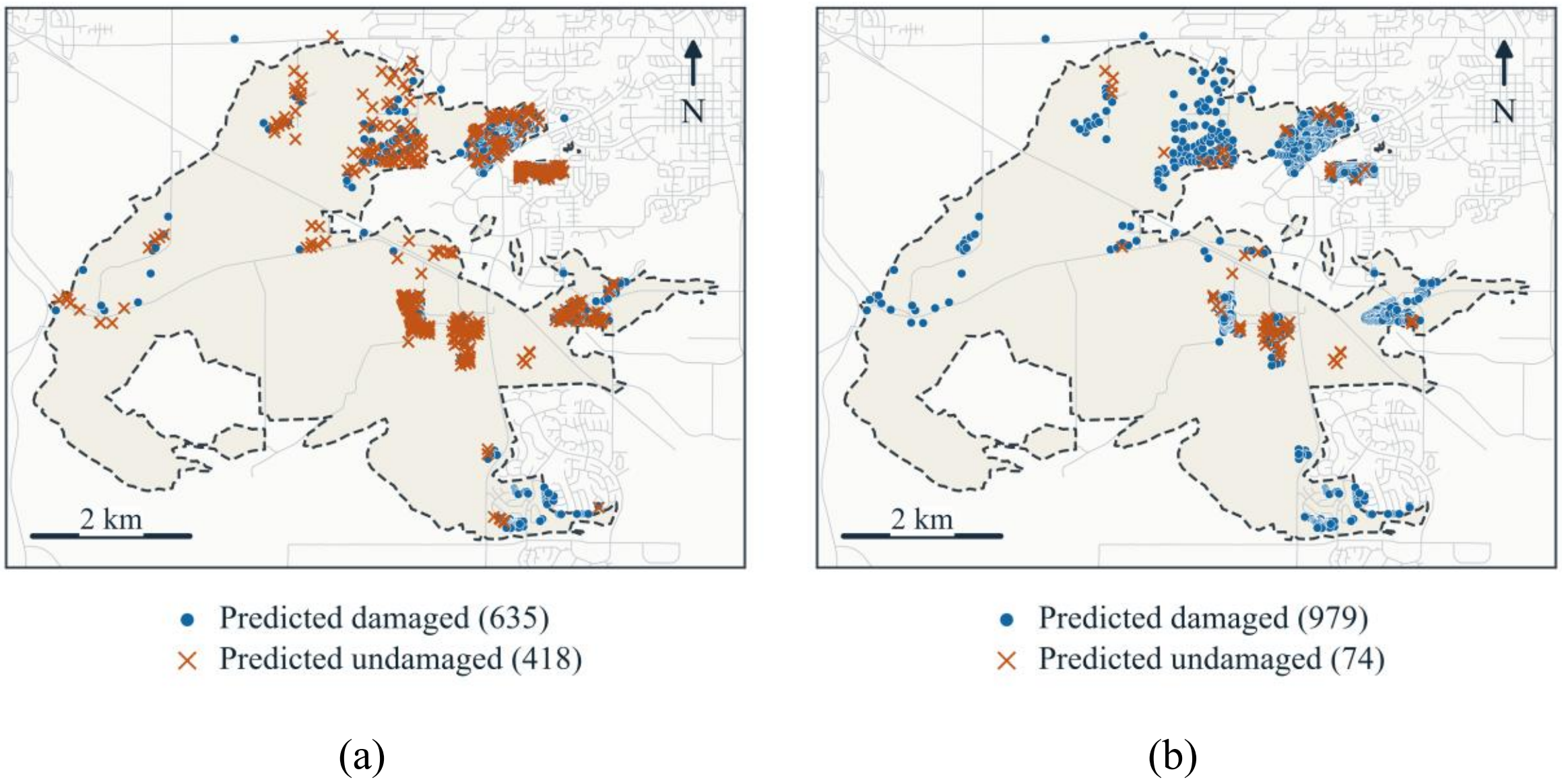

Figure 13: Spatial distribution of correctly identified and missed damaged buildings in the 2021 Marshall Fire under (a) lower and (b) upper building attribute-mapping scenarios using calibrated damage probabilities and a classification threshold of 0.5051. All buildings shown were recorded as damaged. Dashed lines indicate the mapped wildfire perimeter, and gray lines represent roads.

# 6. Discussion of Model Assumptions, Limitations, and Uncertainties

The proposed damage probability model represents our best effort to characterize structure-level damage probabilities in WUI fires using historical damage observations and physically informed predictors that can be constructed for prospective risk assessment. Nevertheless, the reliability and generalizability of the estimated probabilities are governed by several sources of uncertainty arising from data availability and quality, physical representation of the damage-generating processes, modeling assumptions, and statistical learning. The following discussion examines these limitations and their implications for probabilistic wildfire risk assessment.

**Statistical representativeness and data quality.** A fundamental limitation concerns the statistical representativeness of the DINS database. While the geographic scope of the database provides the basis for defining the conditioning event of the damage probability model, it does not necessarily establish that the inspected buildings constitute a representative sample of all buildings satisfying this condition. Inspection coverage, damage-class representation, and data completeness vary across wildfire incidents, potentially introducing selection bias into the development dataset. Furthermore, although the pooled dataset exhibits a relatively balanced representation of damaged and undamaged buildings, substantial differences exist in damage prevalence, sample sizes, building characteristics, and environmental conditions across incidents. Eaton and Palisades account for 29,222 of the 43,431 development records (67.3%). Their building and exposure distributions may therefore have a strong influence on the fitted model. Missing building attributes introduce additional uncertainty, particularly when severe damage obscures pre-fire characteristics and the likelihood of missing observations depends on the damage outcome. Spatial matching, attribute imputation, and data screening may further introduce errors or restrict the population represented by the development dataset. Systematic evaluation of alternative screening and imputation procedures, together with verified pre-fire building inventories and more representative damage surveys, is needed to improve the statistical foundation of the damage probability estimates.

**Meteorological characterization.** Inadequate characterization of local wind conditions is potentially one of the most consequential limitations of the proposed model. Wind governs fire spread, flame orientation, convective heat transfer, and firebrand generation, transport, and deposition. Its magnitude and direction vary substantially in space and time due to atmospheric dynamics, terrain, vegetation, building configurations, and fire-induced flows. The adopted station-based wind gust and representative wind direction characterize station-based averaged wind speed rather than the local, dynamic conditions governing individual structure exposure and ignition. These approximations introduce uncertainty into both the meteorological predictors and the directional exposure proxies. This may explain, in part, the considerably stronger pooled discrimination performance compared with the discrimination achieved within individual wildfire incidents. The model may capture differences in overall damage potential among incidents more effectively than spatial variations in exposure within individual incidents.

**Representation of fire exposure and building vulnerability.** The proposed exposure proxies provide computationally tractable representations of potential flame contact, radiative heating, and ember exposure using the spatial configuration of surrounding buildings and vegetation. However, they do not explicitly account for source ignition, combustion characteristics, time-dependent fire spread, heat flux, exposure duration, or firebrand generation and deposition. Their spatial thresholds, directional criteria, weighting functions, and geometric representations constitute simplifying assumptions whose physical validity and predictive effectiveness is not established. Additional uncertainty arises from integrating geospatial datasets with different spatial resolutions, acquisition dates, and measurement errors. Building footprints, canopy heights, and mapped surface fuels may not accurately represent the conditions immediately preceding individual wildfire incidents. Similarly, the available building attributes provide only a partial representation of structural vulnerability, with limited information on material properties, assembly configurations, maintenance, retrofitting, and other ignition-relevant characteristics, such as firebrand accumulation near building opening, etc.

**Suppression and emergency response.** The proposed model does not account for suppression activities, structure protection, or emergency response timing, all of which may substantially influence observed damage outcomes. Consequently, the model may attribute successful structure protection or the absence of effective intervention to building and environmental characteristics. The estimated probabilities therefore reflect historical damage outcomes under unobserved and potentially heterogeneous intervention conditions rather than the inherent vulnerability of buildings in the absence of suppression. This limitation may introduce systematic biases when the damage probability model is applied to communities with different suppression capabilities or when evaluating changes in emergency response strategies.

**Wildfire proximity and damage representation.** The conditioning event adopted in this study is defined by the location of a building relative to the mapped wildfire perimeter. This geographic criterion does not imply direct flame contact, a particular exposure intensity, or a uniform level of hazard among buildings satisfying the condition. The proposed model therefore estimates damage probabilities conditional on wildfire proximity rather than a physically resolved measure of fire intensity or exposure. Furthermore, the binary damage representation adopted in this study does not distinguish among different levels of physical damage.

**Model generalizability and probability calibration.** The evaluation results reveal substantial variability in predictive performance and probability reliability across independent wildfire incidents. Although isotonic calibration improves pooled probability accuracy across the held-out incidents, its effectiveness varies among individual incidents, and the improvements are not consistently observed across the development incidents. These findings suggest that the limitations of the proposed damage probability model extend beyond probability miscalibration. Incomplete characterization of local fire exposure, reliance on regional meteorological predictors, incomplete representation of building vulnerability, unobserved suppression activities, and simplifying assumptions in the exposure proxies may collectively restrict the information available to the model. Furthermore, the flexibility of the machine learning algorithms may facilitate the learning of incident-specific relationships that do not generalize to previously unseen wildfire conditions. A common probability calibration function may not recover missing predictive information or correct all epistemic uncertainties arising from these limitations.

Despite all the underlying assumptions and limitations, the proposed framework provides a foundation for integrating physically informed structure-level damage probabilities into probabilistic wildfire risk assessment. However, its broader application requires continued improvements in data representativeness, physical exposure characterization, and cross-incident generalizability.

## 7. Conclusions

This study developed a multivariate, machine learning-based framework for estimating the probability of damage to individual structures in wildland-urban interface (WUI) fires. The model integrates CAL FIRE Damage Inspection (DINS) records for 46,900 buildings across 44 wildfire incidents with complementary building, geospatial, vegetation, and meteorological information. A central methodological contribution was the development of physically informed exposure proxies representing potential flame contact, radiative heating, and ember exposure from surrounding buildings and vegetation. These proxies were integrated with building vulnerability and environmental characteristics to estimate the conditional probability of damage given wildfire proximity. Particular emphasis was placed on evaluating model generalizability across independent wildfire incidents, probability calibration, and interpretation of the learned associations between the predictors and estimated damage probabilities.

Among the five evaluated machine learning algorithms, XGBoost achieved the strongest overall performance on the within-incident testing subset, with a ROC-AUC of 0.883, a PR-AUC of 0.874, and a Brier score of 0.148. When applied to three independently held-out California wildfire incidents, the corresponding discrimination metrics decreased to 0.784 and 0.776, respectively, with considerably lower discrimination within individual incidents. Probability calibration using leave-one-incident-out predictions improved pooled probability accuracy across the held-out incidents, reducing the Brier score from 0.205 to 0.193 and the expected calibration error from 0.117 to 0.074. However, the effectiveness of calibration varied across individual incidents, indicating that a common calibration function may not fully account for differences in damage-generating conditions.

Model interpretation using SHAP (SHapley Additive exPlanations) identified wind gust speed as the most influential predictor, followed by vent screening, terrain slope, fuel moisture, and construction year. Among the proposed exposure proxies, radiation and ember indicators generally exhibited larger contributions to the model output than flame contact indicators. Several learned relationships are consistent with physical understanding of fire exposure and building vulnerability, although their interpretation remains subject to the limitations of the adopted predictors, modeling assumptions, and observational data. The supplementary Marshall Fire case study further demonstrated the sensitivity of predicted damage probabilities to uncertainties in building attributes and illustrated how the damage probability model can be applied to a building inventory with different attribute definitions.

Taken together, the findings suggest that the development of reliable and generalizable WUI structure damage probability assessment depends not only on advances in machine learning and probability calibration but, more fundamentally, on the availability of representative observations and physically meaningful characterization of the damage-generating processes. In particular, inadequate spatiotemporal characterization of local wind and fire exposure, incomplete representation of building vulnerability, unobserved suppression activities, and uncertainties in historical damage inventories remain important challenges. Future research should prioritize improvements in these areas, together with systematic evaluation of exposure representations, broader independent validation, and explicit quantification and propagation of uncertainty in the estimated damage probabilities.

Despite these limitations, the proposed methodology represents a practical step toward structure-level probabilistic damage assessment using currently available data and computational capabilities. In the absence of sufficiently validated and computationally tractable mechanistic models capable of resolving the complex and local processes governing structure ignition and damage across entire communities, physically informed data-driven approaches offer a viable pathway for bridging wildfire hazard characterization and damage assessment. The proposed methodology provides a foundation for incorporating structure-level damage probabilities into end-to-end probabilistic wildfire risk assessment frameworks and establishes a modeling foundation that can be progressively refined as improved observations, physical models, and uncertainty quantification methods become available.

## Acknowledgement

This work was supported by the U.S. Army Engineer Research and Development Center (ERDC) under Contract No. W912HZ25CA008. The authors gratefully acknowledge this support. The authors also gratefully acknowledge the U.S. Army Corps of Engineers for providing building information through the National Structure Inventory (NSI). During the writing process, ChatGPT (GPT-6.2) was used to assist with grammar correction and language refinement.

# Appendix A1: Dataset Composition and Partitioning

Following the data screening and preprocessing procedures described in Section 3, the final California modeling dataset comprises 46,900 building inspection records from 44 wildfire incidents between 2020 and 2025. Of these buildings, 22,764 (48.5%) are classified as damaged and 24,136 (51.5%) as undamaged.

As described in Section 4.1, the model development dataset comprises 43,431 buildings from 41 incidents and is partitioned through stratified random sampling into training (30,401 buildings) and within-incident testing (13,030 buildings) subsets. The remaining 3,469 buildings from the North Complex, Borel, and Mountain fires are reserved for independent model evaluation.

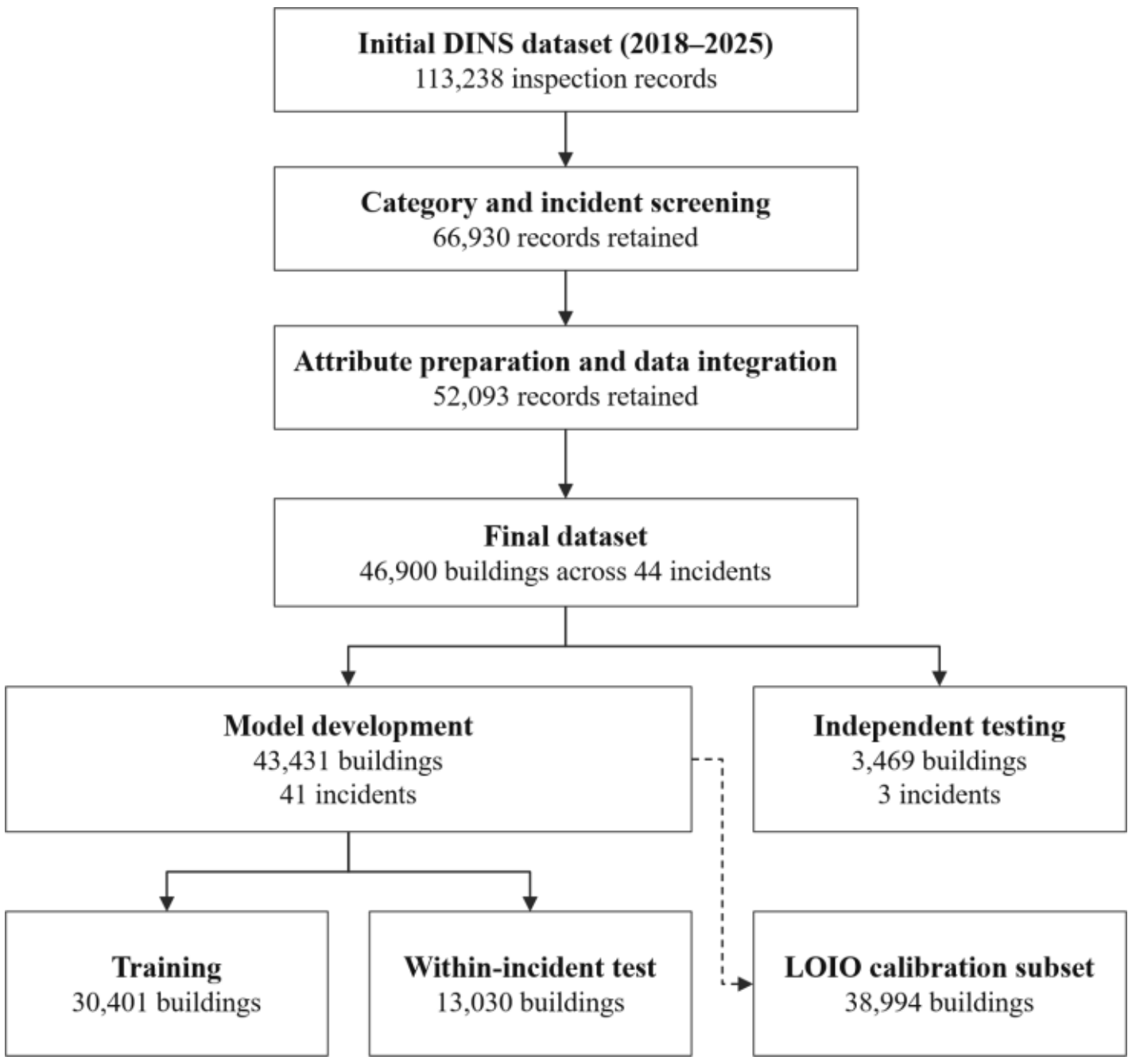

Figure A1: Selection and partitioning of California DINS records. The dashed arrow shows the development subset used for leave-one-incident-out (LOIO) calibration.

For probability calibration, 13 incident groups within the model development dataset satisfy the eligibility criteria described in Section 4.3. The leave-one-incident-out procedure generates 38,994 out-of-incident damage probability predictions and their corresponding observed damage outcomes. For each excluded incident group, the classifier is trained using data from the remaining development incidents. Following model development and evaluation, a separate deployment model is trained using the complete California modeling dataset, retaining the previously established model specification and calibration function.

The supplementary Marshall Fire case study comprises 1,053 damaged buildings and is used to investigate the sensitivity of model predictions to four alternative scenarios for assigning uncertain building attributes. Figure A1 summarizes record selection and partitioning, and Table A1 gives the damage-class counts.

Table A1: Dataset partitions and damage classes. The calibration records are a subset of the development records. Incident counts distinguish fires by name and year. See Table A2 for the individual allocations.

| Dataset or subset | Incidents | Records | Damaged | Undamaged | Damaged (%) |
| --- | --- | --- | --- | --- | --- |
| California dataset | 44 | 46,900 | 22,764 | 24,136 | 48.5 |
| Development | 41 | 43,431 | 20,972 | 22,459 | 48.3 |
| Training | 41 | 30,401 | 14,680 | 15,721 | 48.3 |
| Within-incident testing | 41 | 13,030 | 6,292 | 6,738 | 48.3 |
| Held-out evaluation | 3 | 3,469 | 1,792 | 1,677 | 51.7 |
| Calibration subset | 13 | 38,994 | 20,034 | 18,960 | 51.4 |
| Marshall case study | 1 | 1,053 | 1,053 | 0 | 100.0 |

Figure A2 shows the annual counts used to calculate the missing fractions in Figure 1. Each bar counts records with a missing value for the indicated attribute in that year and damage class. A record missing both attributes contributes to both panels.

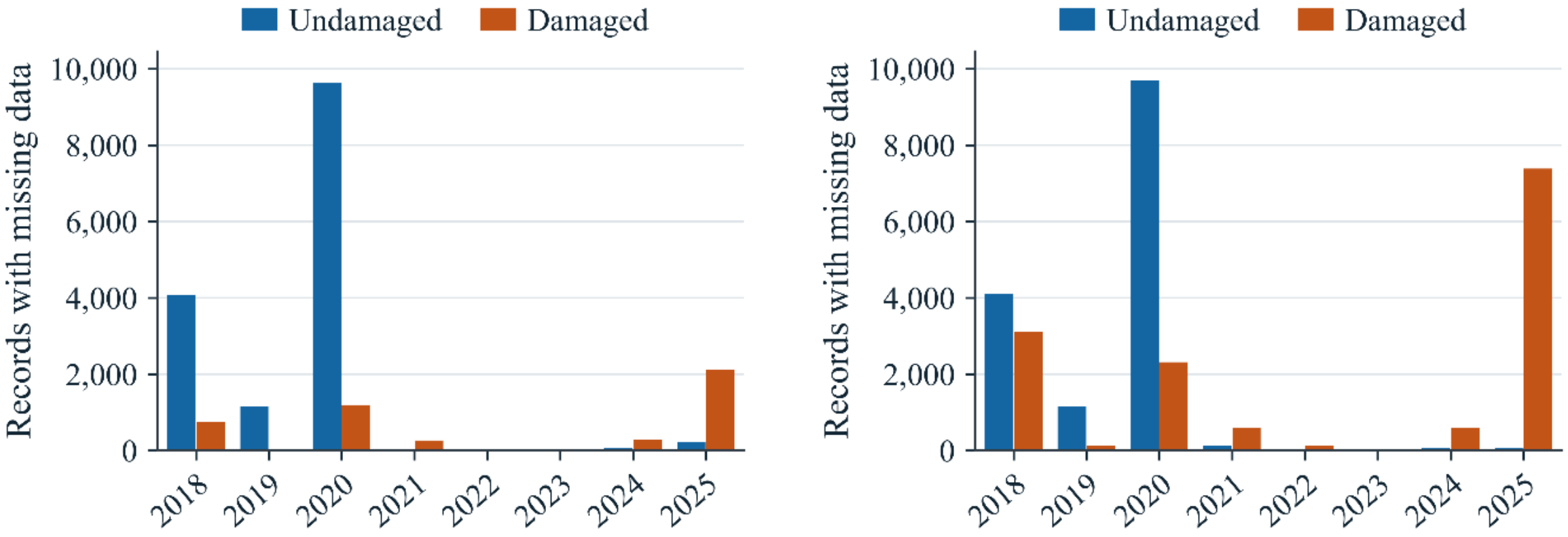

(a) Roof construction

(b) Window pane type

Figure A2: Annual counts of DINS records with missing values for (a) roof construction and (b) window pane type, by damage class, 2018–2025. Counts refer to the 113,238 records before incident screening and imputation.

# Appendix A2: Wildfire Incident Inventory and Dataset Allocation

Table A2 identifies each wildfire by name and year. Development records are divided between training and within-incident testing. Held-out records contribute to neither subset. The calibration column identifies the development incidents whose omitted predictions enter the calibration pool. The 2021 and 2024 French fires were treated as one group for leave-one-incident-out calibration.

Table A2: California incident inventory and allocation of structures.

| Year | Incident | Use | Records | Damaged (%) | Training | Testing | Calibration |
|---|---|---|---|---|---|---|---|
| 2020 | Apple | Develop. | 67 | 11.9 | 47 | 20 | No |
| 2020 | August Complex | Develop. | 63 | 3.2 | 45 | 18 | No |
| 2020 | Blue Ridge | Develop. | 313 | 3.8 | 210 | 103 | Yes |
| 2020 | Bond | Develop. | 460 | 7.8 | 307 | 153 | Yes |
| 2020 | North Complex | Held out | 1,725 | 75.2 | — | — | No |
| 2020 | Quail | Develop. | 51 | 29.4 | 34 | 17 | No |
| 2020 | Sheep | Develop. | 94 | 12.8 | 60 | 34 | No |
| 2020 | Silverado | Develop. | 785 | 0.0 | 553 | 232 | No |
| 2020 | Stagecoach | Develop. | 75 | 8.0 | 51 | 24 | No |
| 2020 | Zogg | Develop. | 322 | 43.5 | 212 | 110 | Yes |
| 2021 | Antelope | Develop. | 111 | 11.7 | 81 | 30 | No |
| 2021 | Beckwourth | Develop. | 257 | 19.5 | 171 | 86 | No |
| 2021 | Cache | Develop. | 77 | 83.1 | 50 | 27 | No |
| 2021 | Caldor | Develop. | 2,537 | 22.4 | 1,765 | 772 | Yes |
| 2021 | Dixie | Develop. | 2,316 | 39.9 | 1,627 | 689 | Yes |
| 2021 | Fawn | Develop. | 602 | 26.2 | 418 | 184 | Yes |
| 2021 | French | Develop. | 226 | 11.1 | 151 | 75 | Yes |
| 2021 | McFarland | Develop. | 50 | 20.0 | 35 | 15 | No |
| 2021 | River | Develop. | 297 | 34.7 | 203 | 94 | No |
| 2021 | Salt | Develop. | 56 | 53.6 | 39 | 17 | No |
| 2021 | Tamarack | Develop. | 274 | 2.2 | 188 | 86 | No |
| 2022 | Coastal | Develop. | 131 | 23.7 | 90 | 41 | No |
| 2022 | Fairview | Develop. | 265 | 12.5 | 176 | 89 | No |
| 2022 | Fork | Develop. | 94 | 26.6 | 67 | 27 | No |
| 2022 | McKinney | Develop. | 223 | 52.0 | 161 | 62 | No |
| 2022 | Mill | Develop. | 282 | 46.8 | 202 | 80 | No |
| 2022 | Mosquito | Develop. | 457 | 10.5 | 319 | 138 | Yes |
| 2022 | Oak | Develop. | 274 | 35.4 | 207 | 67 | No |
| 2022 | Peter | Develop. | 68 | 29.4 | 47 | 21 | No |
| 2023 | Highland | Develop. | 58 | 39.7 | 39 | 19 | No |
| 2024 | Aero | Develop. | 85 | 3.5 | 56 | 29 | No |
| 2024 | Airport | Develop. | 153 | 47.7 | 112 | 41 | No |
| 2024 | Apache | Develop. | 70 | 24.3 | 54 | 16 | No |
| 2024 | Borel | Held out | 322 | 50.6 | — | — | No |
| 2024 | Bridge | Develop. | 632 | 8.9 | 436 | 196 | Yes |
| 2024 | Franklin | Develop. | 613 | 8.0 | 444 | 169 | Yes |
| 2024 | French | Develop. | 155 | 4.5 | 121 | 34 | Yes |
| 2024 | Line | Develop. | 258 | 1.2 | 183 | 75 | No |
| 2024 | Mountain | Held out | 1,422 | 23.3 | — | — | No |
| 2024 | Nixon | Develop. | 55 | 30.9 | 44 | 11 | No |
| 2024 | Park | Develop. | 1,139 | 29.1 | 782 | 357 | Yes |
| 2024 | Thompson | Develop. | 164 | 17.7 | 114 | 50 | No |
| 2025 | Eaton | Develop. | 17,755 | 57.6 | 12,523 | 5,232 | Yes |
| 2025 | Palisades | Develop. | 11,467 | 65.1 | 7,977 | 3,490 | Yes |

Develop. denotes a development incident. Testing refers to the within-incident testing subset. A dash indicates that all records were held out. “Yes” identifies records included in the calibration pool.

# Appendix A3: Model Predictors and Their Statistical Characteristics

Table A3 reports all 29 observed levels of the seven categorical predictors. Table A4 summarizes the 11 numerical predictors in their original units for the full California dataset, including the held-out incidents. The distributions describe the sample after screening. They are not physical limits on inputs for future fires.

Each one-hot indicator equals one when its category is present and zero otherwise. An unseen category is represented by zeros across the indicators for that predictor. Numerical inputs are standardized in the XGBoost preprocessing pipeline. SHAP contributions from the indicators of each categorical predictor are summed for interpretation. CatBoost uses the original categorical variables.

Table A3: Categorical predictor levels and frequencies in the 46,900 California records.

| Predictor | Category | Records | Share (%) |
| --- | --- | --- | --- |
| Structure category | Multiple residences | 1,029 | 2.19 |
| Structure category | Nonresidential commercial | 1,102 | 2.35 |
| Structure category | Other minor structure | 12,407 | 26.45 |
| Structure category | Single residence | 32,362 | 69.00 |
| Roof construction | Asphalt | 31,004 | 66.11 |
| Roof construction | Concrete | 633 | 1.35 |
| Roof construction | Metal | 6,336 | 13.51 |
| Roof construction | Other | 285 | 0.61 |
| Roof construction | Tile | 8,314 | 17.73 |
| Roof construction | Wood | 328 | 0.70 |
| Eave configuration | Enclosed | 10,212 | 21.77 |
| Eave configuration | No eaves | 7,544 | 16.09 |
| Eave configuration | Unenclosed | 29,144 | 62.14 |
| Vent screening | Mesh screen $\leq$ 1/8 in. | 9,191 | 19.60 |
| Vent screening | Mesh screen $>$ 1/8 in. | 24,369 | 51.96 |
| Vent screening | No vents | 12,348 | 26.33 |
| Vent screening | Unscreened | 992 | 2.12 |
| Patio or carport | Combustible | 14,019 | 29.89 |
| Patio or carport | No patio cover/carport | 30,004 | 63.97 |
| Patio or carport | Noncombustible | 2,877 | 6.13 |
| Window pane type | Multiple panes | 23,108 | 49.27 |
| Window pane type | No windows | 4,691 | 10.00 |
| Window pane type | Single pane | 19,101 | 40.73 |
| Primary fuel group | Grass (GR) | 3,231 | 6.89 |
| Primary fuel group | Grass–shrub (GS) | 12,830 | 27.36 |
| Primary fuel group | Non-burnable | 9,855 | 21.01 |
| Primary fuel group | Shrub (SH) | 1,117 | 2.38 |
| Primary fuel group | Timber litter (TL) | 17,395 | 37.09 |
| Primary fuel group | Timber-understory (TU) | 2,472 | 5.27 |

Table A4**:** Numerical predictors in the 46,900 records before standardization. SD denotes the sample standard deviation. Construction years are displayed as whole years. A zero exposure proxy means that no eligible mapped source contributed under the specified selection rules. A zero fine-fuel load indicates no modeled fine fuel in the buffer. The building radiation and ember proxies are dimensionless because area is divided by squared distance. The corresponding canopy proxies have units of length because the numerator is a volume.

| Predictor (unit) | Mean | SD | Minimum | Maximum | Zeros (%) |
| --- | --- | --- | --- | --- | --- |
| Construction year (year) | 1961 | 27 | 1850 | 2022 | 0.0 |
| 10-hour dead-fuel moisture (%) | 9.12 | 2.31 | 3.57 | 16.46 | 0.0 |
| Wind gust speed (m/s) | 19.88 | 6.17 | 5.70 | 27.38 | 0.0 |
| Building flame contact ($m^2$) | 24.97 | 72.17 | 0.00 | 418.60 | 87.0 |
| Canopy flame contact ($m^3$) | 335.46 | 1,059.58 | 0.00 | 9,719.90 | 78.2 |
| Building radiation (1) | 44.28 | 94.14 | 0.00 | 959.21 | 21.6 |
| Canopy radiation (m) | 1,287.85 | 3,225.27 | 0.00 | 28,822.58 | 3.1 |
| Canopy ember exposure (m) | 4.04 | 4.36 | 0.00 | 26.69 | 0.3 |
| Building ember exposure (1) | 0.23 | 0.21 | 0.00 | 1.16 | 14.9 |
| Terrain slope (°) | 6.84 | 5.13 | 0.30 | 34.23 | 0.0 |
| Fine-fuel load ($kg/m^2$) | 0.20 | 0.32 | 0.00 | 1.57 | 21.0 |

# Appendix A4: Marshall Fire attribute mapping

Table A5 translates the Marshall survey into the seven building characteristics used by the deployed model. The same spatial, fuel, terrain, and weather inputs are used in all four scenarios. The roof and vent indicators describe what was recorded in the survey. The assigned categories are assumptions for sensitivity analysis.

Table A5: Mapping of Marshall Fire survey observations to DINS building characteristics.

| Model predictor | Marshall observation | Lower scenario | Upper scenario | Random scenario |
| --- | --- | --- | --- | --- |
| Structure category | Residential survey | Single residence | Single residence | Single residence |
| Construction year | Const_yr | Recorded year | Recorded year | Recorded year |
| Roof construction | Fire-resistant roof reported | Concrete | Asphalt | Asphalt, concrete, metal, or tile |
| Roof construction | Fire-resistant roof absent or unreported | Wood | Wood | Wood |
| Vent screening | Vents visible | Unscreened | Mesh > 1/8 in. | Any of the four vent categories |
| Vent screening | Vents not visible or unreported | No vents | No vents | No vents |
| Eave configuration | No equivalent field | Enclosed | No eaves | Enclosed, unenclosed, or no eaves |
| Window pane type | No equivalent field | Multiple panes | Single pane | Multiple panes or single pane |
| Patio or carport | No equivalent field | Noncombustible | No patio or carport | Combustible, noncombustible, or none |

The lower and upper assignments use the lowest and highest category-specific damage fractions among the eligible categories in the California reference data. The intermediate scenario averages the lower and upper predictions for each structure separately on each probability scale. It does not assign an additional category. The random scenario draws uniformly from the listed categories using a fixed seed of 2042. The survey fields Roof construction and Vent screening are coded as binary indicators. Missing indicators are treated as zero in the implementation.